\documentclass[10pt,twocolumn,letterpaper]{article}

\usepackage[pagenumbers]{cvpr} 

\newif\ifshowcomments
\showcommentstrue

\usepackage{pifont}
\usepackage{float}
\newcommand{\cmark}{\ding{51}}
\newcommand{\xmark}{\ding{55}}

\usepackage{tabularx}
\usepackage{enumitem}

\definecolor{cvprblue}{rgb}{0.21,0.49,0.74}
\usepackage[pagebackref,breaklinks,colorlinks,allcolors=cvprblue]{hyperref}

\def\confName{CVPR}
\def\confYear{2027}

\title{SLALOM: \underline{S}treaming \underline{L}ocalization \underline{A}nd \underline{L}ong-term \underline{O}bject \underline{M}apping from Video
}

\author{
Tom Fischer$^{1}$ \quad
Xiaojie Zhang$^{1}$ \quad
Lukas Rosenberger Schmid$^{1}$ \\ 
Wolfram Burgard$^{1}$ \quad
Cordelia Schmid$^{2}$\\[3pt]
$^{1}$University of Technology Nuremberg \\
$^{2}$Inria, École normale supérieure, CNRS, PSL Research University\\[3pt]
{\tt\small \{tom.fischer, xiaojie.zhang, lukas.rosenberger.schmid,
wolfram.burgard\}@utn.de}\\
{\tt\small cordelia.schmid@inria.fr}
}

\begin{document}
\maketitle

\begin{figure*}[h]
    \centering
    \includegraphics[width=\linewidth]{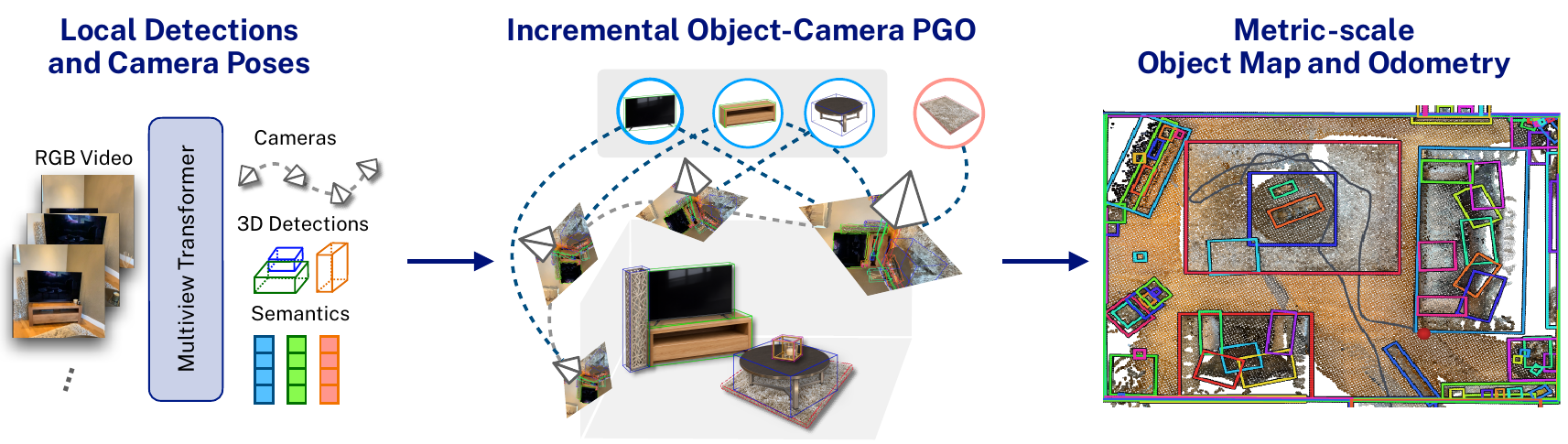}
    \caption{\textbf{Overview of SLALOM.} A multi-view transformer predicts camera poses, amodal 3D cuboids, and semantic embeddings from short RGB video windows (left). Detections are associated with persistent object landmarks, whose repeated observations provide long-range constraints for incremental joint camera--object optimization (middle). The resulting metric-scale object map and camera trajectory are updated as new frames arrive (right).}
    \label{fig:teaser}
\end{figure*}

\begin{abstract}

Feed-forward 3D reconstruction models estimate camera motion and scene geometry from RGB video, but typically lack persistent representations of individual objects.
We present SLALOM, a streaming RGB-only system for joint camera localization and persistent, metric-scale object mapping.
At its core is a jointly trained multi-view transformer that predicts camera poses, amodal 3D cuboids, and semantic embeddings from short video windows.
Local detections are integrated into a persistent object map, where repeated observations of the same objects introduce long-range constraints into an incremental camera–object factor graph.
Joint optimization refines both camera trajectories and object geometry, allowing object mapping and localization to reinforce one another.
On CA-1M, SLALOM achieves 20.7 AP$_{15}$ and 14.2 AP$_{25}$ for full-scene object mapping, outperforming MapDet3D, which achieves 16.5 AP$_{15}$ and 10.6 AP$_{25}$ and uses ground-truth camera poses.
On ScanNetV2, SLALOM achieves an absolute trajectory error of 10.2 cm after Sim(3) alignment and 16.9 cm after scale-preserving SE(3) alignment, while simultaneously constructing a persistent object map.
Ablations demonstrate that joint refinement and long-range object association improve both mapping and localization.
Project page: \href{https://fischer-tom.github.io/projects/slalom/}{fischer-tom.github.io/projects/slalom/}.

\end{abstract}
    
\section{Introduction}
\label{sec:intro}



Understanding 3D scenes from video requires accurate camera localization and a consistent representation of objects, including their positions, spatial extents, and semantic identities.
Visual SLAM provides a powerful framework for estimating camera trajectories and maintaining consistent maps~\cite{carlone2025slam}, but these maps are often not directly organized around semantic objects, limiting their utility for higher-level scene understanding.
Object-level representations offer a compact and interpretable description of the environment, capturing object positions, spatial extents, and semantic information.
However, constructing such a representation from a moving camera is challenging:
objects may be partially visible, become occluded, or leave the field of view entirely before reappearing much later from a different viewpoint.
Object SLAM addresses this limitation through persistent object landmarks~\cite{yang2019cubeslam,adkins2024obvislam, zins2022oaslam,salas2013slam++}. However, existing approaches typically combine separately obtained object detections with geometric tracking and often require known camera intrinsics.

Recent feed-forward reconstruction models have made substantial progress in estimating camera motion and dense geometry directly from RGB images~\cite{wang2025vggt,wang2026vggt,keetha2026mapanything}, with streaming extensions supporting inference over longer video sequences~\cite{wang2025continuous,zhuo2026streaming,wu2026point3r,chen2026ttt3r,lan2026stream3r,chen2026geometric, li2026wint3r, maggio2026vggt, maggio2026vggt2}. 
These models provide a strong foundation for localization and geometric scene understanding, but their predictions do not directly yield persistent objects with semantic identities and metric dimensions.
Meanwhile, recent 3D object detection methods can recover object geometry from multiple views~\cite{cao2026vggtdet, xu2024mvsdet, lazarow2026rooms}, but generally do not exploit persistent object observations to predict and refine camera trajectories over extended video sequences. 
Bridging these capabilities requires a system that not only integrates local predictions into a consistent object map, but also uses the resulting landmarks to improve localization. 
This is particularly challenging when both camera motion and object geometry must be estimated from RGB video without externally provided camera poses or depth.

In this work, we present SLALOM, a streaming RGB-only system for joint camera localization and persistent, metric-scale semantic object mapping (Fig.~\ref{fig:teaser}).
Building on VGGT-$\Omega$~\cite{wang2026vggt}, we jointly train camera prediction and an amodal multi-view detector on short windows of sequential video frames.
From a shared multi-view representation, the model predicts camera motion, oriented 3D cuboids, and semantic embeddings.
Unlike predictions restricted to visible object regions, amodal cuboids describe complete object extents, providing more consistent geometric representations across viewpoints and partial occlusions.
Metric supervision enables predictions from different windows to share a common physical scale.

To construct a persistent map, SLALOM transforms local detections into a common coordinate frame using the estimated camera trajectory and associates them with existing object landmarks through geometric proximity and semantic compatibility.
Object landmarks persist in the map even after the corresponding objects leave the field of view and can be rediscovered hundreds of frames later, introducing long-range constraints into an incremental camera–object factor graph.
By jointly refining camera poses and cuboids, the system uses these repeated observations to reduce accumulated trajectory drift while maintaining a consistent map.
The resulting object map thus serves both as a compact semantic representation of the scene and as a source of geometric constraints for camera localization.

Our main contributions are:
\begin{itemize}
    \item A jointly trained multi-view model that predicts metric camera motion, amodal 3D cuboids, and semantic embeddings directly from short RGB video windows, without externally supplied camera parameters or depth.

    \item A persistent, metric-scale object mapping framework that exploits long-range object associations to jointly refine camera poses and object geometry through incremental factor graph optimization.
    
    \item Competitive RGB-only object mapping and camera localization, outperforming pose-assisted RGB mapping methods on CA-1M and achieving trajectory estimation accuracy comparable to recent streaming reconstruction and SLAM methods on ScanNetV2.

\end{itemize}%

\section{Related Work}
\label{sec:related_work}

\begin{figure*}[ht]
    \centering
    \includegraphics[width=\linewidth]{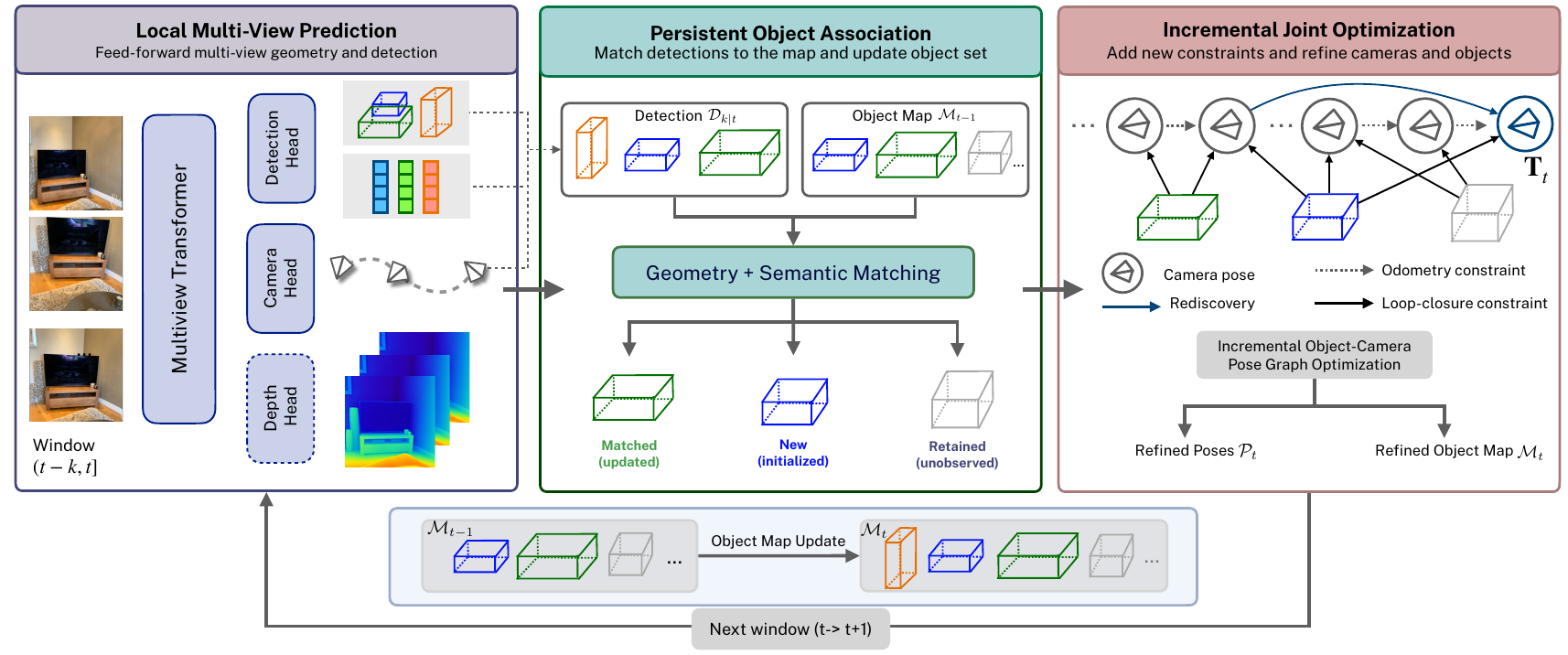}
    \caption{\textbf{Overview of the proposed streaming object mapping pipeline.} (Left) A multi-view transformer jointly predicts camera poses, amodal 3D cuboids, and semantic embeddings from short RGB windows, with auxiliary depth supervision during training. (Middle) Geometric and semantic association matches detections to persistent landmarks, initializes new objects, and retains unobserved ones. (Right) Camera odometry and object observations form an incremental factor graph, where rediscovered landmarks provide long-range constraints for joint camera--object optimization. The refined trajectory and object map are reused in subsequent windows.}
    \label{fig:method}
\end{figure*}

\subsection{Visual SLAM and Object-Level Mapping}
\label{sec:related_slam}

Visual SLAM estimates camera motion and a persistent map through geometric correspondences, optimization, and loop closure~\cite{carlone2025slam,mur2015orb,mur2017orb,campos2021orb,teed2021droid, yunus2021manhattanslam}.
While effective for localization, these methods typically represent scenes through geometric primitives or dense reconstructions rather than persistent semantic object landmarks.
Object SLAM instead uses persistent objects as landmarks, optimizing camera poses alongside known object models or parameterized representations
~\cite{salas2013slam++,yang2019cubeslam, nicholson2018quadricslam,zins2022oaslam, adkins2024obvislam,schmid2024khronos}.
These approaches demonstrate the benefits of object-based localization, but typically rely on separate object detection and geometric tracking components, whose predictions are integrated during mapping.
SLALOM builds on the principle of object-based localization but jointly predicts camera motion, amodal 3D cuboids, and semantic embeddings from a shared, learned multi-view representation. 
Repeated observations of persistent object landmarks constrain both camera poses and object geometry through incremental optimization.


\subsection{Feed-Forward 3D Reconstruction}
\label{sec:related_reconstruction}

Feed-forward 3D reconstruction methods estimate scene geometry and camera motion directly from RGB images. 
DUSt3R~\cite{wang2024dust3r} and MASt3R~\cite{leroy2024grounding} introduced learned pairwise reconstruction and geometric matching, with subsequent methods extending geometric inference to larger image collections~\cite{yang2025fast3r,cabon2025must3r}. 
VGGT~\cite{wang2025vggt} unified camera parameter estimation and dense reconstruction within a multi-view transformer, with subsequent approaches further advancing feed-forward geometric prediction and metric-scale reconstruction~\cite{wang2026pi,wang2026vggt,keetha2026mapanything}. 

Streaming approaches extend feed-forward reconstruction to long video sequences through mechanisms such as recurrent states, spatial memory, and overlapping temporal windows
~\cite{wang2025continuous,lan2026stream3r, wu2026point3r,li2026wint3r,chen2026ttt3r, yuan2026infinitevggt,zhuo2026streaming, chen2026geometric}.
Learned reconstruction has also been integrated into SLAM systems, including MASt3R-SLAM~\cite{murai2025mast3r} and VGGT-SLAM~\cite{maggio2026vggt,maggio2026vggt2}, which combine geometric predictions with tracking and optimization.
While these methods provide accurate camera localization and detailed geometric reconstructions, they typically do not explicitly maintain persistent semantic object landmarks.
SLALOM leverages the geometric priors of feed-forward reconstruction models to construct a compact, metric-scale object map, in which repeated object observations provide additional constraints on the camera trajectory.

\subsection{Image-Based 3D Object Detection}
\label{sec:related_detection}

Monocular 3D object detection estimates object locations, dimensions, and orientations from individual images, using geometric constraints and learned priors to resolve depth and scale ambiguities~\cite{mousavian20173d,brazil2019m3d,wang2021fcos3d,zhang2023monodetr, brazil2023omni3d,lazarow2025cubify,li2024unimode,zhang2025detect,huang2026wilddet3d, fischer2025unified}.
Multi-view detection methods improves geometric estimation through volumetric features, 3D queries, or geometric feature lifting~\cite{rukhovich2022imvoxelnet,wang2022detr3d,liu2022petr,xu2023nerf,xu2024mvsdet, huang2025nerf, moliner2025sparse}, but often rely on known camera poses.

Recent pose-free multi-view scene understanding approaches extend feed-forward reconstruction with semantic and instance-level predictions over reconstructed 3D geometry~\cite{barberteguy2026pano3d,zhou2026ff3r,
zhu2026eps3d,qu2026segvggt}.
Explicit 3D object detection without externally supplied camera poses has received comparatively less attention.
VGGT-Det~\cite{cao2026vggtdet} addresses pose-free multi-view 3D object detection, while Rooms from Motion~\cite{lazarow2026rooms} recovers object maps and camera poses from unordered image collections.
SLALOM addresses the complementary setting of online video processing, incrementally maintaining a persistent, metric-scale object map and jointly refining camera poses and object landmarks as new observations become available.

For streaming object perception, DetAny4D~\cite{hou2026detany4d} jointly predicts camera motion and prompt-conditioned 3D boxes.
Other approaches, including MapDet3D~\cite{yang2026map}, BoxFusion~\cite{lan2025boxfusion} and Boxer~\cite{detone2026boxer} accumulate object detections across views using externally supplied camera poses, with BoxFusion additionally relying on depth observations.
SLALOM combines pose-free multi-view object detection with persistent online object mapping. 
Rather than using estimated camera poses solely to integrate detections, SLALOM exploits repeated object observations as long-range constraints for joint refinement of the camera trajectory and object map.


\section{Method}
\label{sec:method}

\subsection{Overview}
\label{sec:method_overview}

Given a stream of RGB images $\{I_t\}_{t\geq 0}$, our system incrementally estimates camera poses and maintains a persistent map of oriented 3D cuboids with semantic embeddings.
As illustrated in Fig.~\ref{fig:method}, we first jointly predict camera motion and 3D objects from short RGB windows (Sec.~\ref{sec:method_detector}).
The resulting detections are transformed into a common coordinate frame using the estimated camera poses and associated with object landmarks (Sec.~\ref{sec:method_association}).
Camera odometry and object observations are incorporated into an incremental factor graph that jointly refines camera poses and object cuboids (Sec.~\ref{sec:method_optimization}).
The refined estimates are reused for subsequent mapping and association.

\subsection{Geometry-Aware 3D Object Detection}
\label{sec:method_detector}

\textbf{Backbone.}
We build on VGGT-$\Omega$~\cite{wang2026vggt}, which provides multi-view geometric features and camera pose estimates directly from RGB images.
Following window-based approaches to streaming reconstruction~\cite{li2026wint3r}, we process the video in overlapping windows $\mathcal{W}_t=(I_{t-w+1},\ldots,I_t)$ of $w$ consecutive frames.
We use four-frame windows as a trade-off between accuracy and throughput (Tab.~\ref{tab:supp_window}).
We jointly train the object detector and fine-tune the pretrained aggregator, camera head, and depth head, keeping the image encoder frozen.

\textbf{Detector.}
We adopt a simplified two-stage deformable detector based on 3D-MOOD and MapDet3D~\cite{yang20253dmood,yang2026map}, without denoising training, scale prediction, or conditioning on known camera parameters.

A proposal head predicts objectness scores and 2D boxes for individual feature tokens.
For each view, the highest-scoring proposals initialize object queries and spatial references, which a multi-scale deformable decoder refines using the contextualized backbone features.
For each view $k$, the detector predicts
\begin{equation}
    \mathcal{D}_{k|t} =
    \left\{
        \left(\mathcal{B}_{ki}^{C},
        o_{ki}, \mathbf{s}_{ki}\right)
    \right\}_{i=1}^{N_{k|t}},
\end{equation}
where $\mathcal{B}_{ki}^{C} =
(\mathbf{c}_{ki}^{C}, \mathbf{d}_{ki}, \mathbf{R}_{ki}^{C})$ denotes an amodal oriented 3D cuboid with camera-frame center $\mathbf{c}_{ki}^{C}\in\mathbb{R}^3$, dimensions $\mathbf{d}_{ki}\in\mathbb{R}_+^3$, and orientation $\mathbf{R}_{ki}^{C}\in SO(3)$, obtained from the continuous 6D rotation representation~\cite{zhou2019continuity}.
The remaining outputs $o_{ki}$ and $\mathbf{s}_{ki}$ denote an objectness score and a semantic embedding, respectively.
The camera head predicts window-relative camera poses
$\mathcal{T}_t=\{\mathbf{T}_{tk}\}_{k=t-w+1}^{t}$,
where $\mathbf{T}_{tk}\in SE(3)$ maps coordinates
from camera $k$ to the last camera of the window.

\textbf{Geometric supervision.}
We assign predicted queries in each view to ground-truth objects using Hungarian matching~\cite{kuhn1955hungarian}, based on objectness and 3D cuboid geometry.
Matched cuboids are supervised with center, dimension, and orientation losses, accounting for the 24 equivalent cuboid axis parameterizations.
Objectness is supervised with balanced binary cross-entropy, and 2D spatial references with $\ell_1$ and GIoU losses against projected ground-truth cuboids.
We also supervise the proposal stage and intermediate decoder layers.

\textbf{Semantic supervision.}
To support object association, we align predicted semantic embeddings $\mathbf{s}_{ki}$ with their corresponding category embeddings from the SigLIP2 text encoder~\cite{tschannen2025siglip}, using cosine alignment and an InfoNCE contrastive loss.
At inference, semantic embeddings are predicted directly, without additional image encoders or text prompts.

\begin{table*}[t]
    \centering
    \small
    \begin{tabularx}{\linewidth}{l c XXXXXXXXX}
        \toprule
        & & \multicolumn{6}{c}{CA-1M}
        & \multicolumn{3}{c}{ScanNet200} \\
        \cmidrule(lr){3-8}\cmidrule(lr){9-11}
        Method & GT poses
        & AP$_{15}$ & AP$_{25}$ & AP$_{50}$
        & AR$_{15}$ & AR$_{25}$ & AR$_{50}$
        & AP$_{15}$ & AP$_{25}$ & AP$_{50}$ \\
        \midrule
        \multicolumn{11}{l}{\textbf{RGB-D methods}} \\
        \addlinespace[2pt]
        BoxFusion~\cite{lan2025boxfusion}
        & \cmark
        & \underline{30.0} & 21.6 & \hphantom{0}4.5
        & \underline{46.0} & \underline{39.1}
        & \underline{17.8}
        & 25.5 & 21.0 & \hphantom{0}6.2 \\
        Boxer~\cite{detone2026boxer}
        & \cmark
        & 29.9 & \underline{25.4}
        & \textbf{\hphantom{0}9.2}
        & 37.1 & 33.8 & \textbf{19.3}
        & \underline{32.3} & \underline{28.4}
        & \textbf{11.4} \\
        \midrule
        \multicolumn{11}{l}{\textbf{RGB methods}} \\
        \addlinespace[2pt]
        MapDet3D~\cite{yang2026map}
        & \cmark
        & 16.5 & 10.6 & \hphantom{0}1.4
        & \textbf{65.1} & \textbf{50.8} & 15.5
        & 27.6 & 22.7 & \hphantom{0}6.2 \\
        Boxer~\cite{detone2026boxer}
        & \cmark
        & 12.3 & \hphantom{0}8.3 & \hphantom{0}2.0
        & 20.4 & 16.6 & \hphantom{0}7.6
        & 25.9 & 20.6 & \hphantom{0}5.1 \\
        SLALOM
        & \xmark
        & 20.7 & 14.2 & \hphantom{0}3.5
        & 31.4 & 24.0 & \hphantom{0}8.8
        & 30.1 & 20.2 & \hphantom{0}2.6 \\
        SLALOM (window Sim(3))$^\dagger$
        & \cmark
        & \textbf{32.7} & \textbf{26.1}
        & \hphantom{0}\underline{8.7}
        & 41.7 & 35.1 & 15.6
        & \textbf{42.7} & \textbf{35.1}
        & \underline{10.1} \\
        \bottomrule
    \end{tabularx}
    \caption{
        \textbf{Class-agnostic full-scene 3D object mapping (AP and AR in \%).}
        All methods except SLALOM use ground-truth camera poses and RGB-D methods additionally use depth.
        ScanNet200 Boxer results use the fixed LVISPlus vocabulary as prompts.
        Our primary RGB-only method estimates camera poses and metric scale, with rigid SE(3) alignment applied only for evaluation.
        $^\dagger$Window Sim(3) is a diagnostic setting that uses
        ground-truth camera poses and per-window scale correction
        during scene inference.
    }
    \label{tab:scene_detection}
\end{table*}

\textbf{Training objective.}
We jointly optimize the detection, camera, and depth prediction tasks using
\begin{equation}
    \mathcal{L}
    = \lambda_{\mathrm{det}}\mathcal{L}_{\mathrm{det}}
    + \lambda_{\mathrm{cam}}\mathcal{L}_{\mathrm{cam}}
    + \lambda_{\mathrm{depth}}\mathcal{L}_{\mathrm{depth}},
    \label{eq:training_objective}
\end{equation}
where $\mathcal{L}_{\mathrm{det}}$ combines geometric, objectness, 2D box, and semantic losses.
The camera and depth losses follow VGGT-$\Omega$~\cite{wang2026vggt}.
Depth prediction serves as an auxiliary training task and is not required during mapping.
Appendix~\ref{sec:supp_model} details the architecture, losses, semantic targets, and training configuration.

\subsection{Persistent Object Association}
\label{sec:method_association}

\textbf{Persistent scene representation.}
Across windows, we maintain a global camera trajectory
$\mathcal{P}_t=\{\mathbf{T}_k\}_{k=0}^{t}$
and object map
\begin{equation}
    \mathcal{M}_t =
    \left\{
        \left(\mathcal{B}_j^W,
        \bar{\mathbf{s}}_j,\mathcal{H}_j\right)
    \right\}_{j=1}^{K_t},
\end{equation}
where $\mathbf{T}_k\in SE(3)$ transforms coordinates from camera $k$ to the global frame, $\mathcal{B}_j^W$ denotes the corresponding world frame cuboid, $\bar{\mathbf{s}}_j$ its aggregated semantic embedding, and $\mathcal{H}_j$ its observation history.
Landmarks are retained even when they are not currently observed.

\textbf{Incremental integration.}
For each window, we apply non-maximum suppression to remove redundant detections.
Window-relative camera poses provide odometry constraints and initialize new global camera poses.
Detections are transformed into world coordinates for association with $\mathcal{M}_{t-1}$.
To avoid duplicate integration, each frame contributes detections only once: the initial window contributes all views, while subsequent windows contribute only their newest view.
Larger window strides allow multiple views to be integrated per forward pass (Tab.~\ref{tab:supp_strided}).

\textbf{Object association.}
We match incoming detections to existing landmarks using geometric proximity and semantic compatibility.
For detection $i$ and landmark $j$, let $D_{ij}=\|\mathbf{c}_i^W-\mathbf{c}_j^W\|_2$ denote their center distance.
An association is admissible if
\begin{equation}
D_{ij}\leq\tau_c,
\qquad
\operatorname{sim}(\mathbf{s}_i,\bar{\mathbf{s}}_j)
\geq\tau_s,
\end{equation}
where $\operatorname{sim}$ denotes cosine similarity.
A one-to-one Hungarian assignment first maximizes the number of admissible matches, then minimizes their total center distance.
Matched detections update existing landmarks and their observation histories, while unmatched detections initialize new landmarks.
New landmarks are merged with overlapping, semantically compatible existing landmarks, retaining the older identity and at most one observation per frame.
Appendix~\ref{sec:supp_mapping} details the association and merging thresholds.

\subsection{Incremental Joint Optimization}
\label{sec:method_optimization}

\textbf{Joint camera--object optimization.}
We jointly refine camera poses and persistent object landmarks using an incremental factor graph.
Each window contributes relative-pose constraints between its newest camera and preceding context views, while repeated object observations connect temporally distant cameras through shared landmarks.
To reduce redundant constraints, we select representative observations from nearby viewpoints for optimization, retaining complete histories for semantic aggregation and map scoring.

We optimize the global trajectory $\mathcal{P}_t$ and world-frame cuboids $\mathcal{B}_t=\{\mathcal{B}_j^W\}_{j=1}^{K_t}$:
\begin{equation}
\begin{aligned}
\min_{\mathcal{P}_t,\mathcal{B}_t}\quad
&\sum_{(a,b)\in\mathcal{E}_t^{\mathrm{cam}}}
\left\|
\operatorname{Log}\left(
\mathbf{T}_{ab}^{-1}
\mathbf{T}_a^{-1}\mathbf{T}_b
\right)
\right\|_{\Sigma_{ab}^{\mathrm{cam}}}^{2}
\\
&+\frac{1}{8}
\sum_{(k,i,j)\in\mathcal{K}_t}
\min_{\pi\in\Pi}
\left\|
\mathcal{C}\left(
\mathbf{T}_k^{-1}\cdot\mathcal{B}_j^W
\right)
-
\mathcal{C}_{\pi}\left(
\mathcal{B}_{ki}^{C}
\right)
\right\|_{\Sigma_{\mathrm{box}}}^{2},
\end{aligned}
\label{eq:joint_optimization}
\end{equation}
Here, $\mathcal{E}_t^{\mathrm{cam}}$ indexes relative camera measurements $\mathbf{T}_{ab}$ from camera $b$ to $a$, and $\mathcal{K}_t$ contains selected camera--object associations $(k,i,j)$.
The function $\mathcal{C}(\mathcal{B})$ returns the stacked coordinates of the eight cuboid corners, and $\mathcal{C}_\pi$ permutes their ordering according to $\pi\in\Pi$ to account for equivalent cuboid parameterizations.
We use the covariance-weighted norm $\|r\|_\Sigma^2=r^\top\Sigma^{-1}r$.

We solve the graph incrementally using iSAM2~\cite{kaess2012isam2}, fixing the first camera pose and requiring no final batch refinement.
The refined camera and landmark estimates are reused for subsequent association, allowing rediscovered objects to constrain earlier parts of the trajectory.
Appendix~\ref{sec:supp_mapping} details observation selection, measurement covariances, and optimization settings.

\textbf{Geometric support filtering.}
After optimization, we evaluate each landmark against all associated observations, including those excluded from the factor graph.
Observations with an oriented 3D IoU of at least 0.25 with the refined cuboid contribute geometric support.
For the output map, we retain landmarks supported by at least three distinct frames and use the number of supporting observations as their confidence score.

\begin{table*}[t]
    \centering
    \small
    \begin{tabularx}{\linewidth}{l X X X X X X X}
        \toprule
        & \multicolumn{4}{c}{Sim(3)-aligned}
        & \multicolumn{2}{c}{Metric SE(3)}
        & \\
        \cmidrule(lr){2-5}
        \cmidrule(lr){6-7}
        Method
        & ATE $\downarrow$
        & FPE $\downarrow$
        & RPE$_t$ $\downarrow$
        & RPE$_r$ $\downarrow$
        & ATE $\downarrow$
        & FPE $\downarrow$
        & FPS $\uparrow$ \\
        & \multicolumn{3}{c}{[cm]}
        & [deg]
        & \multicolumn{2}{c}{[cm]}
        & \\
        \midrule

        \textbf{Visual Odometry and SLAM} &&&&&&& \\
        \addlinespace[2pt]
        DROID-SLAM~\cite{teed2021droid}
        & 17.2 & 22.0
        & \hphantom{0}2.74 & \hphantom{0}0.82
        & -- & -- & 15.6 \\

        MASt3R-SLAM~\cite{murai2025mast3r}
        & 15.5 & 14.5
        & \hphantom{0}6.27 & \hphantom{0}1.22
        & -- & -- & 10.0 \\

        VGGT-SLAM 2.0~\cite{maggio2026vggt2}
        & 10.8 & \underline{11.0}
        & \hphantom{0}7.09 & \hphantom{0}3.23
        & -- & -- & 20.0 \\

        CalfVO~\cite{yugay2026calfvo}
        & 23.7 & 35.9
        & \hphantom{0}\underline{1.98}
        & \hphantom{0}\underline{0.58}
        & \underline{27.3} & \underline{37.7}
        & \textbf{70.0} \\
        \midrule

        \textbf{Streaming reconstruction} &&&&&&& \\
        \addlinespace[2pt]
        CUT3R~\cite{wang2025continuous}
        & 71.9 & 81.9
        & \hphantom{0}4.62 & \hphantom{0}1.38
        & -- & -- & \underline{18.8} \\

        TTT3R~\cite{chen2026ttt3r}
        & 31.8 & 41.6
        & \hphantom{0}5.48 & \hphantom{0}2.03
        & -- & -- & 17.5 \\

        InfiniteVGGT~\cite{yuan2026infinitevggt}
        & 44.3 & 45.6
        & 14.40 & \hphantom{0}5.13
        & -- & -- & \hphantom{0}6.5 \\

        LingBot-Map~\cite{chen2026geometric}
        & \hphantom{0}\textbf{9.3}
        & \hphantom{0}\textbf{9.7}
        & \hphantom{0}3.31 & \hphantom{0}0.96
        & -- & -- & 10.8 \\

        \midrule
        \textbf{Persistent object mapping} &&&&&&& \\
        \addlinespace[2pt]

        SLALOM
        & \underline{10.2} & 13.0
        & \hphantom{0}\textbf{1.68}
        & \hphantom{0}\textbf{0.51}
        & \textbf{16.9} & \textbf{17.9}
        & 16.0 \\

        \bottomrule
    \end{tabularx}
    \caption{
    \textbf{Camera trajectory estimation on 100 ScanNetV2 test scenes.}
    We report absolute trajectory error (ATE), final-position error (FPE), and relative translation and rotation errors (RPE) between consecutive evaluated frames.
    Sim(3) alignment corrects global scale, while metric SE(3) alignment preserves it.
    SLAM methods serve as references with dedicated tracking and optimization.
    FPS is measured for all methods on a single H100 GPU per processed frame.
    }
    \label{tab:scannet_full_trajectory}
\end{table*}

\section{Experiments}
\label{sec:experiments}

We evaluate SLALOM on full-scene object mapping (Sec.~\ref{sec:exp_scene}), camera trajectory estimation (Sec.~\ref{sec:exp_trajectory}), followed by ablations of the model and the mapping pipeline (Sec.~\ref{sec:exp_ablations}).
We further examine semantic recognition
(Sec.~\ref{sec:exp_semantics}) and present qualitative results (Sec.~\ref{sec:exp_qualitative}).
Appendix~\ref{sec:supp_model} describes the model and training configuration, while Appendices~\ref{sec:supp_mapping} and \ref{sec:supp_eval} provide the mapping parameters and evaluation protocols, respectively.

\subsection{Experimental Setup}
\label{sec:exp_setup}

\textbf{Datasets and metrics.}
We evaluate class-agnostic full-scene 3D object mapping on CA-1M~\cite{lazarow2025cubify} and ScanNetV2~\cite{dai2017scannet} with the ScanNet200 annotations~\cite{rozenberszki2022language}.
We report average precision (AP) for both datasets and average recall (AR) for CA-1M at 3D IoU thresholds of 0.15, 0.25, and 0.50.
We evaluate oriented 3D IoU on CA-1M and axis-aligned 3D IoU on ScanNet200, converting predicted cuboids to their enclosing axis-aligned boxes for the latter.
Predicted maps are evaluated after rigid SE(3) alignment, preserving the estimated metric scale.
Our model is trained on CA-1M and evaluated on ScanNet200 without dataset-specific fine-tuning.
We sample every fifth frame on CA-1M and, following MapDet3D and BoxFusion~\cite{yang2026map,lan2025boxfusion}, every 25th frame on the ScanNet200 validation set.
Unless stated otherwise, we process overlapping windows of four sampled frames, advancing by one sampled frame per step.

For camera localization, we use the 100 ScanNetV2~\cite{dai2017scannet} test scenes, uniformly sampling every fifth frame for all methods.
We report absolute trajectory error (ATE), final-position error (FPE), and relative translation and rotation errors (RPE$_t$ and RPE$_r$).
Since most other methods estimate trajectories up to an unknown scale, we report SIM(3)-aligned errors.
For SLALOM and CalfVO~\cite{yugay2026calfvo}, we also report SE(3)-aligned errors, which preserve the predicted metric scale.
Appendix~\ref{sec:supp_eval} further details the evaluation protocols.

\subsection{Full-Scene 3D Object Mapping}
\label{sec:exp_scene}

We investigate whether SLALOM can construct accurate object maps without relying on externally supplied camera poses. 
While all competing methods receive ground-truth camera poses, SLALOM estimates camera motion and metric 3D cuboids directly from RGB video.
We additionally evaluate a diagnostic setting with ground-truth camera poses and per-window scale correction (window Sim(3)) to assess mapping performance under improved camera and scale estimates.

Despite estimating its own camera poses, SLALOM outperforms the pose-assisted RGB methods on CA-1M, achieving 20.7 AP$15$ and 14.2 AP$25$ (Tab.~\ref{tab:scene_detection}).
MapDet3D achieves substantially higher recall (50.8 AR$_{25}$), but lower average precision, publishing approximately 8 times more boxes than our method.
With window SIM(3) correction, our AP$_{25}$ increases to 26.1, slightly exceeding RGB-D Boxer at 25.4.

SLALOM also generalizes to ScanNet200 without dataset-specific fine-tuning, achieving 30.1 AP$_{15}$ and exceeding both RGB competitors.
However, at AP$_{50}$, SLALOM falls behind the pose-assisted RGB methods, indicating that coarse object localization transfers more effectively than precise cuboid estimation.
Window Sim(3) correction increases AP$_{15}$ to 42.7 and AP$_{25}$ to 35.1, highlighting the remaining impact of camera pose and metric scale errors.

To better understand these limitations, we examine individual sources of mapping error in an oracle analysis (Tab.~\ref{tab:supp_oracle}), where metric object-center estimation emerges as the bottleneck.
Replacing predicted centers with their ground-truth counterparts increases AP$_{25}$ from 14.2 to 25.4 on CA-1M and from 20.2 to 37.2 on ScanNet200.
Appendix~\ref{sec:supp_results} provides a detailed error analysis and additional per-frame detection results (Tab.~\ref{tab:ca1m_detection}).

\subsection{Camera Trajectory Estimation}
\label{sec:exp_trajectory}
We investigate whether persistent object mapping can be achieved without compromising camera localization accuracy.
SLALOM achieves an ATE of 10.2cm and a final-position error of 13.0cm after Sim(3) alignment (Tab.~\ref{tab:scannet_full_trajectory}), approaching the global trajectory accuracy of LingBot-Map (9.3cm ATE).
It also achieves the lowest relative translation and rotation errors among the compared methods, at 1.68cm and 0.51$^\circ$, respectively.
These results demonstrate accurate local motion estimation from short RGB windows, while the ablations in Sec.~\ref{sec:exp_ablations} highlight the additional benefits of persistent object constraints for global trajectory consistency.

Under metric SE(3) alignment, SLALOM achieves 16.9cm ATE and 17.9cm final-position error after SE(3) alignment, indicating that scale estimation remains a source of trajectory error.
Appendix~\ref{sec:supp_results} (Fig.~\ref{fig:supp_stride} and Tab.~\ref{tab:supp_motion}) further evaluates trajectory estimation under varying input frame rates and analyzes the effect of differences in inter-frame camera motion between the training and evaluation datasets.

\begin{table}[t]
    \centering
    \small
    \begin{tabularx}{\linewidth}{l X X X X}
        \toprule
        Variant
        & AP$_{25}\uparrow$
        & AR$_{25}\uparrow$
        & ATE$\downarrow$
        & FPE$\downarrow$ \\
        \midrule
        \textbf{Full system}
        & \textbf{14.20} & \textbf{24.02}
        & \textbf{\hphantom{0}8.69} & \textbf{10.41} \\
        \midrule
        \multicolumn{5}{@{}l}{\emph{Joint optimization}} \\
        No refinement
        & -\hphantom{0}2.81 & -\hphantom{0}3.57
        & +\hphantom{0}2.75 & +\hphantom{0}5.42 \\
        Camera-only
        & -\hphantom{0}1.68 & -\hphantom{0}2.34
        & +\hphantom{0}0.98 & +\hphantom{0}1.64 \\
        Object-only
        & -\hphantom{0}2.67 & -\hphantom{0}4.50
        & +\hphantom{0}2.75 & +\hphantom{0}5.42 \\
        \midrule
        \multicolumn{5}{@{}l}{\emph{Optimized object parameters}} \\
        Center only
        & -\hphantom{0}0.36 & -\hphantom{0}0.58
        & +\hphantom{0}0.12 & +\hphantom{0}0.21 \\
        Center + size only
        & -\hphantom{0}0.22 & -\hphantom{0}0.35
        & +\hphantom{0}0.19 & +\hphantom{0}0.21 \\
        \midrule
        \multicolumn{5}{@{}l}{\emph{Object association}} \\
        No semantic gating
        & -\hphantom{0}2.34 & -\hphantom{0}3.87
        & +\hphantom{0}1.08 & +\hphantom{0}1.51 \\
        \midrule
        \multicolumn{5}{@{}l}{\emph{Geometric support}} \\
        All tracks
        & +\hphantom{0}0.72 & +\hphantom{0}3.28
        & \hphantom{+0}0.00 & \hphantom{+0}0.00 \\
        Count-based ranking
        & -\hphantom{0}3.52 & \hphantom{+0}0.00
        & \hphantom{+0}0.00 & \hphantom{+0}0.00 \\
        \bottomrule
    \end{tabularx}
    \caption{
        \textbf{Scene inference ablations on CA-1M.}
        The full system reports absolute values and all other rows
        show changes relative to the full system.
        AP and AR differences are in percentage points,
        while ATE and FPE differences are in cm.
        Trajectory errors use metric SE(3) alignment.
    }
    \label{tab:scene_ablations}
\end{table}

\subsection{Ablation Studies}
\label{sec:exp_ablations}

We examine the contributions of the scene inference pipeline on CA-1M and evaluate architectural and training choices on both CA-1M and ScanNet200.
For the latter, we use a reduced training schedule of 50k iterations and a smaller effective batch size.

\textbf{Scene inference ablations.}
Joint camera--object optimization improves both mapping and localization.
To isolate the effect of refinement, we retain the track assignments of the full system (Appendix~\ref{sec:supp_eval}).
Disabling joint refinement reduces AP$_{25}$ by 2.8 points and increases metric ATE from 8.7 to 11.4cm (Tab.~\ref{tab:scene_ablations}).
Refining only cameras or object cuboids yields smaller improvements, demonstrating the benefit of jointly optimizing both.
Restricting cuboid refinement to object centers causes only a small degradation, suggesting that center consistency provides much of the benefit, with dimension and orientation refinement contributing additional improvements.

\begin{figure}
    \centering
    \includegraphics[width=0.9\linewidth]{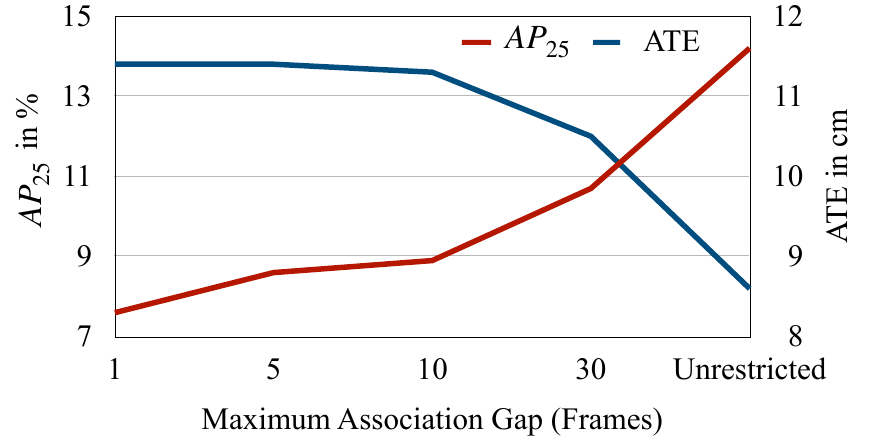}
    \caption{\textbf{Effect of long-range object association on CA-1M.}
    We vary the maximum temporal gap between observations associated with the same object.
    Beyond this gap, reobserved objects initialize new tracks instead of introducing long-range constraints into the factor graph.
    Allowing longer association gaps improves object mapping
    accuracy (AP$_{25}$) and reduces camera trajectory error (ATE).
    ``Unrestricted'' denotes unrestricted association and corresponds to the behavior of the full system.
    ATE is evaluated after metric SE(3) alignment.}
    \label{fig:assoc}
\end{figure}

Maintaining persistent object identities across long temporal gaps benefits both mapping and localization.
We examine this by restricting the maximum gap between successive observations of a landmark (Fig.~\ref{fig:assoc}).
Restricting this gap to 30 frames reduces AP$_{25}$ from 14.2 to 10.7 and increases ATE from 8.7 to 10.5cm.
At a gap of one frame, AP$_{25}$ drops further to 7.6, while final-position error increases from 10.4 to 16.1cm.

Semantic compatibility complements geometric proximity during object association, with the removal of semantic gating reducing AP$_{25}$ by 2.3 points.
Geometric support also provides a more informative confidence score than observation count alone: replacing geometric support-based ranking with observation-count ranking reduces AP$_{25}$ by 3.5 points at unchanged recall.
Retaining all tracks slightly improves AP$_{25}$ and recall but produces substantially more objects and visually clutters the maps.
We therefore retain geometric support filtering to favor compact object maps.

\begin{table}[t]
    \centering
    \small
    \begin{tabularx}{\linewidth}{l X X X X}
        \toprule
        & \multicolumn{2}{c}{CA-1M}
        & \multicolumn{2}{c}{ScanNet200} \\
        \cmidrule(lr){2-3}\cmidrule(l){4-5}
        Configuration
        & AP$_{15}$ & AP$_{25}$
        & AP$_{15}$ & AP$_{25}$ \\
        \midrule
        \textbf{Full model (50k)}
        & 20.4 & 14.2 & 29.8 & 19.0 \\
        \midrule
        \multicolumn{5}{@{}l}{\emph{Detection architecture}} \\
        Frozen backbone
        & -14.3 & -\hphantom{0}9.9
        & -10.6 & -\hphantom{0}9.8 \\
        Truncated cuboids
        & -\hphantom{0}3.2 & -\hphantom{0}4.0
        & -\hphantom{0}4.1 & -\hphantom{0}4.3 \\
        Learned window scale
        & -\hphantom{0}0.2
        & -\hphantom{0}0.7
        & -\hphantom{0}0.1 & -\hphantom{0}1.0 \\
        \midrule
        \multicolumn{5}{@{}l}{\emph{Additional capabilities}} \\
        No depth prediction
        & -\hphantom{0}0.3
        & -\hphantom{0}0.2
        & +\hphantom{0}0.4
        & \hphantom{+0}0.0 \\
        Latest-view only
        & -\hphantom{0}0.6 & -\hphantom{0}0.7
        & +\hphantom{0}1.2 & +\hphantom{0}0.2 \\
        \bottomrule
    \end{tabularx}
    \caption{\textbf{Training ablations under a reduced schedule.}
    We evaluate class-agnostic AP (\%) after rigid SE(3) alignment of predicted camera poses.
    The full model reports absolute values and ablations report percentage-point differences.}
    \label{tab:training_ablations}
\end{table}

\begin{figure*}
    \centering
    \includegraphics[width=0.95\linewidth]{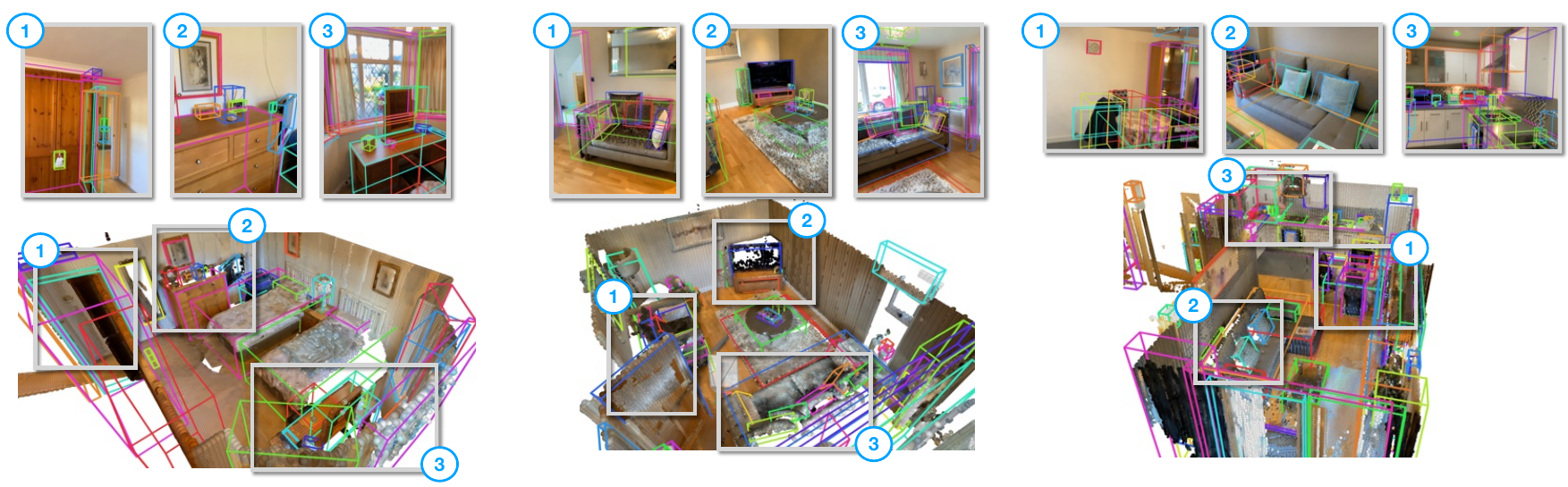}
    \caption{\textbf{Qualitative full-scene object mapping on CA-1M.}
Three scenes with selected RGB frames and local cuboid predictions (top), and accumulated object maps overlaid on ground-truth scene point clouds (bottom). 
Numbered regions link the input views to their corresponding locations in each map.}
    \label{fig:qualitatives}
\end{figure*}

\paragraph{Architecture and training ablations.}
Adapting pretrained geometric features is important for accurate object mapping.
Freezing the pretrained backbone reduces AP$_{15}$ by 14.3 points on CA-1M and 10.6 points on ScanNet200 (Tab.~\ref{tab:training_ablations}).
Amodal cuboids provide more consistent object centers and spatial extents across viewpoints, facilitating geometric association and landmark merging.
Supervising truncated rather than amodal cuboids reduces AP$_{15}$ by 3.2 and 4.1 points on CA-1M and ScanNet200, respectively.
A separate learned window-scale head and auxiliary depth prediction have limited effects on mapping accuracy.
Restricting detections to the latest view yields mixed results across datasets and prevents the integration of multiple newly observed views per forward pass (Tab.~\ref{tab:supp_strided}).

\subsection{Semantic Recognition of Mapped Objects}
\label{sec:exp_semantics}

We evaluate semantic recognition on ScanNet200
using one-to-one, class-agnostic matches at
3D IoU $\geq 0.25$.
We report Top-1 and Top-5 classification accuracy and use the ScanNet200 category vocabulary for evaluation:
Boxer receives the corresponding category prompts during detection, while our method and BoxFusion use these labels to classify their predicted semantic embeddings.

As shown in Tab.~\ref{tab:semantic}, SLALOM achieves 65.09\% Top-1 and 89.96\% Top-5 accuracy, compared with 63.35\% and 89.78\ for RGB-D Boxer.
These results demonstrate that embeddings learned for object association retain useful category information. 
Since classification is evaluated only on geometrically matched objects, we additionally report geometric recall, which is lower for SLALOM (38.70\%) than RGB-D Boxer (60.86\%).
Recognition accuracy should therefore be interpreted alongside the completeness of the recovered object map.

\begin{table}[t]
    \centering
    \small
    \begin{tabularx}{\linewidth}{l XXX}
        \toprule
        Method
        & AR$_{25}$ $\uparrow$
        & Top-1 $\uparrow$
        & Top-5 $\uparrow$ \\
        \midrule
        \multicolumn{4}{l}{\textit{RGB-D (GT poses)}} \\
        BoxFusion~\cite{lan2025boxfusion}
        & 61.13 & 38.37 & 78.16 \\
        Boxer~\cite{detone2026boxer}
        & 60.86 & 63.35 & 89.78 \\
        \midrule
        \multicolumn{4}{l}{\textit{RGB (GT poses)}} \\
        Boxer~\cite{detone2026boxer}
        & 20.64 & 65.83 & 94.43 \\
        \midrule
        \multicolumn{4}{l}{\textit{RGB (ours, no prompts)}} \\
        SLALOM (SE(3))
        & 38.70 & 65.09 & 89.96 \\
        SLALOM (window Sim(3))
        & 53.17 & 66.84 & 90.01 \\
        \bottomrule
    \end{tabularx}
    \caption{
    Semantic recognition on ScanNet200 at
        class-agnostic 3D IoU $\geq 0.25$.
        Top-1 and Top-5 accuracies are computed only
        over matched objects.
        Boxer uses ScanNet200 category prompts and
        ground-truth camera poses, while our method
        requires no category prompts.
        SE(3) is our primary setting and window Sim(3)
        additionally uses ground-truth camera poses
        and per-window scale correction.
        All values are percentages.
    }
    \label{tab:semantic}
\end{table}

\subsection{Qualitative Results}
\label{sec:exp_qualitative}
Fig.~\ref{fig:qualitatives} illustrates accumulated object maps of SLALOM on three CA-1M scenes, showing how local cuboid predictions
form persistent scene-level representations.
Ground-truth point clouds are used only for visualization.
\section{Conclusion}
\label{sec:conclusion}

We presented SLALOM, a streaming RGB-only system for camera localization and persistent, metric-scale semantic object mapping.
A jointly trained multi-view model predicts camera motion, amodal 3D cuboids, and semantic embeddings, which are integrated into a persistent object map.
Long-range object associations provide constraints for incremental joint optimization, allowing the object map and camera trajectory to mutually refine each other.
Our experiments demonstrate competitive localization and object mapping without externally supplied camera poses or depth.

\textbf{Limitations.}
Our method assumes a static scene, as moving objects can introduce incorrect constraints, and has only been trained on indoor environments.
As demonstrated by the oracle analysis (Tab.~\ref{tab:supp_oracle}), accurate metric object-center estimation remains a key challenge, particularly under domain shift.
Center errors may hinder object association and joint optimization.
The short-window predictor is also sensitive to inter-frame motion outside the training distribution.
While semantic embeddings support association, they are supervised at the category rather than instance level, which can lead to ambiguous associations between nearby objects of the same category.
Learning instance-discriminative representations and modeling independently moving objects are promising directions for future work.


\section{Acknowledgements}
This work was funded in part by the French government under management of Agence Nationale de la Recherche as part of the “France 2030” program,
reference ANR-23-IACL-0008 (PR[AI]RIE-PSAI projet), Cordelia Schmid would like to acknowledge the support by the Korber European Science Prize. 
This work has been partially supported by the German Federal Ministry of Research, Technology and Space (BMFTR) under the Robotics Institute Germany (RIG) and GeniusRobot (BMBF grant no. 01IS24083).
Tom Fischer gratefully acknowledge the scientific support and HPC resources provided by the Erlangen National High Performance Computing Center (NHR@FAU) of the Friedrich-Alexander-Universität Erlangen-Nürnberg (FAU) under the BayernKI project \textbf{\textit{v114be}}. 
BayernKI funding is provided by Bavarian state authorities.

{
    \small
    \bibliographystyle{ieeenat_fullname}
    \bibliography{main}

@String(CVPR= {IEEE Conf. Comput. Vis. Pattern Recog.})

@String(ICCV= {Int. Conf. Comput. Vis.})

@String(ECCV= {Eur. Conf. Comput. Vis.})

@String(CVPR  = {CVPR})

@String(ICCV  = {ICCV})

@String(ECCV  = {ECCV})

@inproceedings{schmid2024khronos,
  author    = {Schmid, Lukas and Abate, Marcus and Chang, Yun and Carlone, Luca},
  title     = {Khronos: A unified approach for spatio-temporal metric-semantic {SLAM} in dynamic environments},
  booktitle = {Proc. Robotics: Science and Systems XX},
  year      = {2024},
  doi       = {10.15607/RSS.2024.XX.081}
}

@inproceedings{wang2025vggt,
  title={{VGGT}: Visual geometry grounded transformer},
  author={Wang, Jianyuan and Chen, Minghao and Karaev, Nikita and Vedaldi, Andrea and Rupprecht, Christian and Novotny, David},
  booktitle={2025 IEEE/CVF Conference on Computer Vision and Pattern Recognition (CVPR)},
  pages={5294--5306},
  year={2025},
  organization={IEEE}
}

@article{wang2026vggt,
  title={{VGGT}-{$\Omega$}},
  author={Wang, Jianyuan and Chen, Minghao and Zhang, Shangzhan and Karaev, Nikita and Sch{\"o}nberger, Johannes and Labatut, Patrick and Bojanowski, Piotr and Novotny, David and Vedaldi, Andrea and Rupprecht, Christian},
  journal={arXiv preprint arXiv:2605.15195},
  year={2026}
}

@inproceedings{keetha2026mapanything,
  title={Mapanything: Universal feed-forward metric {3D} reconstruction},
  author={Keetha, Nikhil and M{\"u}ller, Norman and Sch{\"o}nberger, Johannes and Porzi, Lorenzo and Zhang, Yuchen and Fischer, Tobias and Knapitsch, Arno and Zauss, Duncan and Weber, Ethan and Antunes, Nelson and others},
  booktitle={2026 International Conference on 3D Vision (3DV)},
  pages={499--509},
  year={2026},
  organization={IEEE}
}

@inproceedings{wang2025continuous,
  title={Continuous 3d perception model with persistent state},
  author={Wang, Qianqian and Zhang, Yifei and Holynski, Aleksander and Efros, Alexei A and Kanazawa, Angjoo},
  booktitle={2025 IEEE/CVF Conference on Computer Vision and Pattern Recognition (CVPR)},
  pages={10510--10522},
  year={2025},
  organization={IEEE}
}

@inproceedings{zhuo2026streaming,
  title={Streaming visual geometry transformer},
  author={Zhuo, Dong and Zheng, Wenzhao and Guo, Jiahe and Wu, Yuqi and Zhou, Jie and Lu, Jiwen},
  booktitle={International Conference on Learning Representations},
  volume={2026},
  pages={88055--88072},
  year={2026}
}

@article{wu2026point3r,
  title={Point3r: Streaming {3D} reconstruction with explicit spatial pointer memory},
  author={Wu, Yuqi and Zheng, Wenzhao and Zhou, Jie and Lu, Jiwen},
  journal={Advances in Neural Information Processing Systems},
  volume={38},
  pages={69675--69699},
  year={2026}
}

@inproceedings{chen2026ttt3r,
  title={{TTT3R}: {3D} reconstruction as test-time training},
  author={Chen, Xingyu and Chen, Yue and Xiu, Yuliang and Geiger, Andreas and Chen, Anpei},
  booktitle={International Conference on Learning Representations},
  volume={2026},
  pages={50694--50718},
  year={2026}
}

@inproceedings{lan2026stream3r,
  title={Stream3r: Scalable sequential {3D} reconstruction with causal transformer},
  author={Lan, Yushi and Luo, Yihang and Hong, Fangzhou and Zhou, Shangchen and Chen, Honghua and Lyu, Zhaoyang and Dai, Bo and Yang, Shuai and Loy, Chen Change and Pan, Xingang},
  booktitle={International Conference on Learning Representations},
  volume={2026},
  pages={42746--42768},
  year={2026}
}

@inproceedings{chen2026geometric,
  title={Geometric context transformer for streaming {3D} reconstruction},
  author={Chen, Lin-Zhuo and Gao, Jian and Zhang, Shangzhan and Chen, Yihang and Xue, Nan and Wang, Jianyuan and Rupprecht, Christian and Cao, Xun and Zhu, Xing and Shen, Yujun and others},
  booktitle={European Conference on Computer Vision},
  pages={293--314},
  year={2026},
  organization={Springer}
}

@inproceedings{brazil2023omni3d,
  title={Omni{3D}: A large benchmark and model for {3D} object detection in the wild},
  author={Brazil, Garrick and Kumar, Abhinav and Straub, Julian and Ravi, Nikhila and Johnson, Justin and Gkioxari, Georgia},
  booktitle={2023 IEEE/CVF Conference on Computer Vision and Pattern Recognition (CVPR)},
  pages={13154--13164},
  year={2023},
  organization={IEEE}
}

@inproceedings{lazarow2025cubify,
  title={Cubify anything: Scaling indoor {3D} object detection},
  author={Lazarow, Justin and Griffiths, David and Kohavi, Gefen and Crespo, Francisco and Dehghan, Afshin},
  booktitle={2025 IEEE/CVF Conference on Computer Vision and Pattern Recognition (CVPR)},
  pages={22225--22233},
  year={2025},
  organization={IEEE}
}

@inproceedings{yang2026map,
  title={{Map-Det3D}: Metric feed-forward {3D} reconstruction prior for multi-view {3D} object detection from streaming inputs},
  author={Yang, Yung-Hsu and Piccinelli, Luigi and Rota Bul{\`o}, Samuel and Hong, Sunghwan and Rozumny, Denis and Sch{\"o}nberger, Johannes and Bauer, Zuria and Blum, Hermann and Kontschieder, Peter and Pollefeys, Marc},
  booktitle={European Conference on Computer Vision},
  pages={414--432},
  year={2026},
  organization={Springer}
}

@inproceedings{lan2025boxfusion,
  title={BoxFusion: Reconstruction-Free Open-Vocabulary {3D} Object Detection via Real-Time Multi-View Box Fusion},
  author={Lan, Yuqing and Zhu, Chenyang and Gao, Zhirui and Zhang, Jiazhao and Cao, Yihan and Yi, Renjiao and Wang, Yijie and Xu, Kai},
  booktitle={Computer Graphics Forum},
  volume={44},
  number={7},
  pages={e70254},
  year={2025},
  organization={Wiley Online Library}
}

@inproceedings{murai2025mast3r,
  title={Mast3r-{SLAM}: Real-time dense {SLAM} with {3D} reconstruction priors},
  author={Murai, Riku and Dexheimer, Eric and Davison, Andrew J},
  booktitle={2025 IEEE/CVF Conference on Computer Vision and Pattern Recognition (CVPR)},
  pages={16695--16705},
  year={2025},
  organization={IEEE}
}

@article{maggio2026vggt,
  title={{VGGT-SLAM}: Dense RGB {SLAM} optimized on the sl (4) manifold},
  author={Maggio, Dominic and Lim, Hyungtae and Carlone, Luca},
  journal={Advances in Neural Information Processing Systems},
  volume={38},
  pages={129839--129867},
  year={2026}
}

@article{maggio2026vggt2,
  title={{VGGT-SLAM 2.0}: Real-time dense feed-forward scene reconstruction},
  author={Maggio, Dominic and Carlone, Luca},
  journal={arXiv preprint arXiv:2601.19887},
  year={2026}
}

@inproceedings{dai2017scannet,
  title={ScanNet: Richly-annotated {3D} reconstructions of indoor scenes},
  author={Dai, Angela and Chang, Angel X and Savva, Manolis and Halber, Maciej and Funkhouser, Thomas and Nie{\ss}ner, Matthias},
  booktitle={2017 IEEE conference on computer vision and pattern recognition (CVPR)},
  pages={2432--2443},
  year={2017},
  organization={IEEE}
}

@inproceedings{wang2024dust3r,
  title={Dust3r: Geometric {3D} vision made easy},
  author={Wang, Shuzhe and Leroy, Vincent and Cabon, Yohann and Chidlovskii, Boris and Revaud, Jerome},
  booktitle={2024 IEEE/CVF Conference on Computer Vision and Pattern Recognition (CVPR)},
  pages={20697--20709},
  year={2024},
  organization={IEEE}
}

@inproceedings{leroy2024grounding,
  title={Grounding image matching in {3D} with mast3r},
  author={Leroy, Vincent and Cabon, Yohann and Revaud, J{\'e}r{\^o}me},
  booktitle={European conference on computer vision},
  pages={71--91},
  year={2024},
  organization={Springer}
}

@inproceedings{yang2025fast3r,
  title={Fast3r: Towards {3D} reconstruction of 1000+ images in one forward pass},
  author={Yang, Jianing and Sax, Alexander and Liang, Kevin J and Henaff, Mikael and Tang, Hao and Cao, Ang and Chai, Joyce and Meier, Franziska and Feiszli, Matt},
  booktitle={2025 IEEE/CVF Conference on Computer Vision and Pattern Recognition (CVPR)},
  pages={21924--21935},
  year={2025},
  organization={IEEE}
}

@inproceedings{cabon2025must3r,
  title={Must3r: Multi-view network for stereo {3D} reconstruction},
  author={Cabon, Yohann and Stoffl, Lucas and Antsfeld, Leonid and Csurka, Gabriela and Chidlovskii, Boris and Revaud, Jerome and Leroy, Vincent},
  booktitle={2025 IEEE/CVF Conference on Computer Vision and Pattern Recognition (CVPR)},
  pages={1050--1060},
  year={2025},
  organization={IEEE}
}

@inproceedings{wang2026pi,
  title={$\pi^3$: Permutation-Equivariant Visual Geometry Learning},
  author={Wang, Yifan and Zhou, Jianjun and Zhu, Haoyi and Chang, Wenzheng and Zhou, Yang and Li, Zizun and Chen, Junyi and Pang, Jiangmiao and Shen, Chunhua and He, Tong},
  booktitle={International Conference on Learning Representations},
  volume={2026},
  pages={10481--10497},
  year={2026}
}

@article{yuan2026infinitevggt,
  title={Infinitevggt: Visual geometry grounded transformer for endless streams},
  author={Yuan, Shuai and Yang, Yantai and Yang, Xiaotian and Zhang, Xupeng and Zhao, Zhonghao and Zhang, Lingming and Zhang, Zhipeng},
  journal={arXiv preprint arXiv:2601.02281},
  year={2026}
}

@inproceedings{mousavian20173d,
  title={{3D} bounding box estimation using deep learning and geometry},
  author={Mousavian, Arsalan and Anguelov, Dragomir and Flynn, John and Kosecka, Jana},
  booktitle={Proceedings of the IEEE conference on Computer Vision and Pattern Recognition},
  pages={7074--7082},
  year={2017}
}

@inproceedings{brazil2019m3d,
  title={{M3D-RPN}: Monocular {3D} region proposal network for object detection},
  author={Brazil, Garrick and Liu, Xiaoming},
  booktitle={2019 IEEE/CVF international conference on computer vision (ICCV)},
  pages={9286--9295},
  year={2019},
  organization={IEEE}
}

@inproceedings{wang2021fcos3d,
  title={{FCOS3D}: Fully convolutional one-stage monocular {3D} object detection},
  author={Wang, Tai and Zhu, Xinge and Pang, Jiangmiao and Lin, Dahua},
  booktitle={2021 IEEE/CVF International Conference on Computer Vision Workshops (ICCVW)},
  pages={913--922},
  year={2021},
  organization={IEEE}
}

@article{huang2026wilddet3d,
  title={Wilddet{3D}: Scaling promptable {3D} detection in the wild},
  author={Huang, Weikai and Zhang, Jieyu and Li, Sijun and Duan, Jiafei and Cheng, Yunqian and Cho, Jaemin and Wallingford, Matthew and Soraki, Rustin and Kim, Chris Dongjoo and Liu, Shuo and others},
  year={2026}
}

@inproceedings{wang2022detr3d,
  title={{DETR3D}: {3D} object detection from multi-view images via {3D}-to-{2D} queries},
  author={Wang, Yue and Guizilini, Vitor Campagnolo and Zhang, Tianyuan and Wang, Yilun and Zhao, Hang and Solomon, Justin},
  booktitle={Conference on robot learning},
  pages={180--191},
  year={2022},
  organization={PmLR}
}

@inproceedings{liu2022petr,
  title={Petr: Position embedding transformation for multi-view {3D} object detection},
  author={Liu, Yingfei and Wang, Tiancai and Zhang, Xiangyu and Sun, Jian},
  booktitle={European conference on computer vision},
  pages={531--548},
  year={2022},
  organization={Springer}
}

@inproceedings{rukhovich2022imvoxelnet,
  title={Imvoxelnet: Image to voxels projection for monocular and multi-view general-purpose {3D} object detection},
  author={Rukhovich, Danila and Vorontsova, Anna and Konushin, Anton},
  booktitle={2022 IEEE/CVF Winter Conference on Applications of Computer Vision (WACV)},
  pages={1265--1274},
  year={2022},
  organization={IEEE}
}

@inproceedings{li2026wint3r,
  title={Wint3r: Window-based streaming reconstruction with camera token pool},
  author={Li, Zizun and Zhou, Jianjun and Wang, Yifan and Guo, Haoyu and Chang, Wenzheng and Zhou, Yang and Zhu, Haoyi and Chen, Junyi and Shen, Chunhua and He, Tong},
  booktitle={International Conference on Learning Representations},
  volume={2026},
  pages={59686--59702},
  year={2026}
}

@inproceedings{zhou2019continuity,
  title={On the continuity of rotation representations in neural networks},
  author={Zhou, Yi and Barnes, Connelly and Lu, Jingwan and Yang, Jimei and Li, Hao},
  booktitle={2019 IEEE/CVF Conference on Computer Vision and Pattern Recognition (CVPR)},
  pages={5738--5746},
  year={2019},
  organization={IEEE}
}

@article{tschannen2025siglip,
  title={Siglip 2: Multilingual vision-language encoders with improved semantic understanding, localization, and dense features},
  author={Tschannen, Michael and Gritsenko, Alexey and Wang, Xiao and Naeem, Muhammad Ferjad and Alabdulmohsin, Ibrahim and Parthasarathy, Nikhil and Evans, Talfan and Beyer, Lucas and Xia, Ye and Mustafa, Basil and others},
  journal={arXiv preprint arXiv:2502.14786},
  year={2025}
}

@article{nicholson2018quadricslam,
  title={Quadric{SLAM}: Dual quadrics from object detections as landmarks in object-oriented {SLAM}},
  author={Nicholson, Lachlan and Milford, Michael and S{\"u}nderhauf, Niko},
  journal={IEEE Robotics and Automation Letters},
  volume={4},
  number={1},
  pages={1--8},
  year={2018},
  publisher={IEEE}
}

@article{yang2019cubeslam,
  title={Cube{SLAM}: Monocular 3-d object {SLAM}},
  author={Yang, Shichao and Scherer, Sebastian},
  journal={IEEE Transactions on Robotics},
  volume={35},
  number={4},
  pages={925--938},
  year={2019},
  publisher={IEEE}
}

@inproceedings{salas2013slam++,
  title={{SLAM}++: Simultaneous localisation and mapping at the level of objects},
  author={Salas-Moreno, Renato F and Newcombe, Richard A and Strasdat, Hauke and Kelly, Paul HJ and Davison, Andrew J},
  booktitle={Proceedings of the IEEE conference on computer vision and pattern recognition},
  pages={1352--1359},
  year={2013}
}

@article{mur2015orb,
  title={{ORB-SLAM}: A versatile and accurate monocular {SLAM} system},
  author={Mur-Artal, Raul and Montiel, Jose Maria Martinez and Tardos, Juan D},
  journal={IEEE transactions on robotics},
  volume={31},
  number={5},
  pages={1147--1163},
  year={2015},
  publisher={IEEE}
}

@article{mur2017orb,
  title={{ORB-SLAM2}: An open-source {SLAM} system for monocular, stereo, and {RGB}-d cameras},
  author={Mur-Artal, Raul and Tard{\'o}s, Juan D},
  journal={IEEE transactions on robotics},
  volume={33},
  number={5},
  pages={1255--1262},
  year={2017},
  publisher={IEEE}
}

@article{campos2021orb,
  title={{ORB-SLAM3}: An accurate open-source library for visual, visual--inertial, and multimap {SLAM}},
  author={Campos, Carlos and Elvira, Richard and Rodr{\'\i}guez, Juan J G{\'o}mez and Montiel, Jos{\'e} MM and Tard{\'o}s, Juan D},
  journal={IEEE transactions on robotics},
  volume={37},
  number={6},
  pages={1874--1890},
  year={2021},
  publisher={IEEE}
}

@article{teed2021droid,
  title={{DROID-SLAM}: Deep visual SLAM for monocular, stereo, and {RGB}-d cameras},
  author={Teed, Zachary and Deng, Jia},
  journal={Advances in neural information processing systems},
  volume={34},
  pages={16558--16569},
  year={2021}
}

@inproceedings{zhang2025detect,
  title={Detect anything {3D} in the wild},
  author={Zhang, Hanxue and Jiang, Haoran and Yao, Qingsong and Sun, Yanan and Zhang, Renrui and Zhao, Hao and Li, Hongyang and Zhu, Hongzi and Yang, Zetong},
  booktitle={2025 IEEE/CVF International Conference on Computer Vision (ICCV)},
  pages={1--12},
  year={2025},
  organization={IEEE}
}

@inproceedings{hou2026detany4d,
  title={DetAny4D: Detect Anything 4D Temporally in a Streaming {RGB} Video},
  author={Hou, Jiawei and Zhang, Shenghao and Wang, Can and Gu, Zheng and Ling, Yonggen and Zeng, Taiping and Xue, Xiangyang and Zhang, Jingbo},
  booktitle={Proceedings of the IEEE/CVF Conference on Computer Vision and Pattern Recognition},
  pages={32798--32807},
  year={2026}
}

@article{cao2026vggtdet,
  title={Vggt-det: Mining vggt internal priors for sensor-geometry-free multi-view indoor {3D} object detection},
  author={Cao, Yang and Wu, Feize and Chen, Dave Zhenyu and Zhong, Yingji and Hong, Lanqing and Xu, Dan},
  journal={arXiv preprint arXiv:2603.00912},
  year={2026}
}

@article{xu2024mvsdet,
  title={Mvsdet: Multi-view indoor {3D} object detection via efficient plane sweeps},
  author={Xu, Yating and Li, Chen and Lee, Gim Hee},
  journal={Advances in Neural Information Processing Systems},
  volume={37},
  pages={132824--132842},
  year={2024}
}

@article{huang2025nerf,
  title={Nerf-det++: Incorporating semantic cues and perspective-aware depth supervision for indoor multi-view {3D} detection},
  author={Huang, Chenxi and Hou, Yuenan and Ye, Weicai and Huang, Di and Huang, Xiaoshui and Lin, Binbin and Cai, Deng},
  journal={IEEE Transactions on Image Processing},
  volume={34},
  pages={2575--2587},
  year={2025},
  publisher={IEEE}
}

@inproceedings{xu2023nerf,
  title={Nerf-det: Learning geometry-aware volumetric representation for multi-view {3D} object detection},
  author={Xu, Chenfeng and Wu, Bichen and Hou, Ji and Tsai, Sam and Li, Ruilong and Wang, Jialiang and Zhan, Wei and He, Zijian and Vajda, Peter and Keutzer, Kurt and others},
  booktitle={2023 IEEE/CVF International Conference on Computer Vision (ICCV)},
  pages={23263--23273},
  year={2023},
  organization={IEEE}
}

@inproceedings{detone2026boxer,
  title={Boxer: Robust lifting of open-world {2D} bounding boxes to {3D}},
  author={DeTone, Daniel and Shen, Tianwei and Zhang, Fan and Ma, Lingni and Straub, Julian and Newcombe, Richard and Engel, Jakob},
  booktitle={European Conference on Computer Vision},
  pages={38--55},
  year={2026},
  organization={Springer}
}

@article{lazarow2026rooms,
  title={Rooms from Motion: Un-posed Indoor {3D} Object Detection as Localization and Mapping},
  author={Lazarow, Justin and Kang, Kai and Dehghan, Afshin},
  journal={Advances in Neural Information Processing Systems},
  volume={38},
  pages={159251--159268},
  year={2026}
}

@inproceedings{li2024unimode,
  title={Unimode: Unified monocular {3D} object detection},
  author={Li, Zhuoling and Xu, Xiaogang and Lim, SerNam and Zhao, Hengshuang},
  booktitle={2024 IEEE/CVF Conference on Computer Vision and Pattern Recognition (CVPR)},
  pages={16561--16570},
  year={2024},
  organization={IEEE}
}

@inproceedings{zhang2023monodetr,
  title={Monodetr: Depth-guided transformer for monocular {3D} object detection},
  author={Zhang, Renrui and Qiu, Han and Wang, Tai and Guo, Ziyu and Cui, Ziteng and Qiao, Yu and Li, Hongsheng and Gao, Peng},
  booktitle={2023 IEEE/CVF international conference on computer vision (ICCV)},
  pages={9121--9132},
  year={2023},
  organization={IEEE}
}

@inproceedings{barberteguy2026pano3d,
  title={Pano{3D}: Unified {3D} reconstruction and panoptic segmentation},
  author={Barberteguy, Victor and Iscen, Ahmet and Caron, Mathilde and Fathi, Alireza and Varol, G{\"u}l and Schmid, Cordelia},
  booktitle={European Conference on Computer Vision},
  pages={92--110},
  year={2026},
  organization={Springer}
}

@article{zhou2026ff3r,
  title={{FF3R}: Feedforward Feature {3D} Reconstruction from Unconstrained views},
  author={Zhou, Chaoyi and Wang, Run and Luo, Feng and Pes{\'e}, Mert D and Fan, Zhiwen and Zhong, Yiqi and Huang, Siyu},
  journal={arXiv preprint arXiv:2604.09862},
  year={2026}
}

@article{zhu2026eps3d,
  title={{EPS3D}: End-to-End Feed-Forward {3D} Panoptic Segmentation},
  author={Zhu, Runsong and Guo, Jiaxin and Guo, Xiaoyang and Liu, Zhengzhe and Hui, Ka-Hei and Yin, Wei and Chen, Kai and Chen, Wei and Ren, Weiqiang and Liu, Yunhui and others},
  journal={arXiv preprint arXiv:2606.08980},
  year={2026}
}

@inproceedings{qu2026segvggt,
  title={SegVGGT: Joint {3D} Reconstruction and Instance Segmentation from Multi-View Images},
  author={Qu, Jinyuan and Li, Hongyang and Zhang, Lei},
  booktitle={European Conference on Computer Vision},
  pages={453--471},
  year={2026},
  organization={Springer}
}

@inproceedings{zins2022oaslam,
  title={{OA-SLAM}: Leveraging objects for camera relocalization in visual {SLAM}},
  author={Zins, Matthieu and Simon, Gilles and Berger, Marie-Odile},
  booktitle={2022 IEEE international symposium on mixed and augmented reality (ISMAR)},
  pages={720--728},
  year={2022},
  organization={IEEE}
}

@article{adkins2024obvislam,
  title={{ObVi-SLAM}: Long-term object-visual {SLAM}},
  author={Adkins, Amanda and Chen, Taijing and Biswas, Joydeep},
  journal={IEEE Robotics and automation letters},
  volume={9},
  number={3},
  pages={2909--2916},
  year={2024},
  publisher={IEEE}
}

@inproceedings{yang20253dmood,
  title={{3D-MOOD}: Lifting {2D} to {3D} for monocular open-set object detection},
  author={Yang, Yung-Hsu and Piccinelli, Luigi and Segu, Mattia and Li, Siyuan and Huang, Rui and Fu, Yuqian and Pollefeys, Marc and Blum, Hermann and Bauer, Zuria},
  booktitle={2025 IEEE/CVF International Conference on Computer Vision (ICCV)},
  pages={7429--7439},
  year={2025},
  organization={IEEE}
}

@article{kaess2012isam2,
  title={{iSAM2}: Incremental smoothing and mapping using the Bayes tree},
  author={Kaess, Michael and Johannsson, Hordur and Roberts, Richard and Ila, Viorela and Leonard, John J and Dellaert, Frank},
  journal={The International Journal of Robotics Research},
  volume={31},
  number={2},
  pages={216--235},
  year={2012},
  publisher={Sage Publications, Sage UK: London, England}
}

@inproceedings{moliner2025sparse,
  title={Sparse Multiview Open-Vocabulary {3D} Detection},
  author={Moliner, Olivier and Larsson, Viktor and {\AA}str{\"o}m, Kalle},
  booktitle={2025 IEEE/CVF International Conference on Computer Vision Workshops (ICCVW)},
  pages={2612--2621},
  year={2025},
  organization={IEEE}
}

@article{kuhn1955hungarian,
  title={The Hungarian method for the assignment problem},
  author={Kuhn, Harold W},
  journal={Naval research logistics quarterly},
  volume={2},
  number={1-2},
  pages={83--97},
  year={1955},
  publisher={Wiley Online Library}
}

@misc{yugay2026calfvo,
      title={Monocular Visual Odometry without Calibration or Test-time Optimization},
      author={Vladimir Yugay and Duy-Kien Nguyen and Theo Gevers and Cees G. M. Snoek and Martin R. Oswald},
      year={2026},
      eprint={2510.03348},
      archivePrefix={arXiv},
      primaryClass={cs.CV},
      url={https://arxiv.org/abs/2510.03348},
}

@inproceedings{rozenberszki2022language,
    title={Language-Grounded Indoor {3D} Semantic Segmentation in the Wild},
    author={Rozenberszki, David and Litany, Or and Dai, Angela},
    booktitle = {Proceedings of the European Conference on Computer Vision ({ECCV})},
    year={2022}
}

@inproceedings{yunus2021manhattanslam,
  title={Manhattan{SLAM}: Robust planar tracking and mapping leveraging mixture of manhattan frames},
  author={Yunus, Raza and Li, Yanyan and Tombari, Federico},
  booktitle={2021 IEEE International Conference on Robotics and Automation (ICRA)},
  pages={6687--6693},
  year={2021},
  organization={IEEE}
}

@misc{carlone2025slam,
  title={{SLAM} handbook: From localization and mapping to spatial intelligence},
  author={Carlone, Luca and Kim, Ayoung and Barfoot, Timothy and Cremers, Daniel and Dellaert, Frank},
  year={2025},
  publisher={Cambridge University Press}
}

@article{loshchilov2017decoupled,
  title={Decoupled weight decay regularization},
  author={Loshchilov, Ilya and Hutter, Frank},
  journal={arXiv preprint arXiv:1711.05101},
  year={2017}
}

@article{dellaert2012factor,
  title={Factor graphs and {GTSAM}: A hands-on introduction},
  author={Dellaert, Frank},
  year={2012},
  publisher={Georgia Institute of Technology}
}

@article{umeyama1991least,
  title={Least-squares estimation of transformation parameters between two point patterns},
  author={Umeyama, Shinji},
  journal={IEEE Transactions on pattern analysis and machine intelligence},
  volume={13},
  number={4},
  pages={376--380},
  year={1991},
  publisher={IEEE}
}

@inproceedings{fischer2025unified,
  title={Unified category-level object detection and pose estimation from rgb images using 3d prototypes},
  author={Fischer, Tom and Zhang, Xiaojie and Ilg, Eddy},
  booktitle={2025 IEEE/CVF International Conference on Computer Vision (ICCV)},
  pages={9790--9800},
  year={2025},
  organization={IEEE}
}
}

\section*{Appendix}
\appendix

We provide additional methodological details and experiments to support reproducibility and further analysis of SLALOM.
The appendix is organized as follows:
\begin{enumerate}
    \item Sec.~\ref{sec:supp_model}: model and training details.
    \item Sec.~\ref{sec:supp_mapping}: mapping back-end and factor graph.
    \item Sec.~\ref{sec:supp_eval}: evaluation protocol and refinement ablations.
    \item Sec.~\ref{sec:supp_results}: additional results, \ie, per-frame detection, oracle error analysis, window length, strided inference, frame-rate robustness, qualitative results, and failure cases.
\end{enumerate}

\section{Model and Training}
\label{sec:supp_model}

\paragraph{Architecture.}
We build on the 1B-parameter VGGT-$\Omega$~\cite{wang2026vggt} and fine-tune its aggregator, camera head, and depth head, while keeping its image encoder frozen.
The detector reads the 2048-dimensional tokens of four aggregator layers (4, 11, 17, and 23), projects them to a shared dimension of 256, and augments them with spatial, view, and level embeddings.
It uses the simplified two-stage deformable architecture described in Sec.~\ref{sec:method_detector}, with 100 queries per view and six decoder layers.
Cross-view information is incorporated through the shared multi-view backbone.
Cuboid centers are regressed directly in camera coordinates, dimensions in log space, and rotations in the 6D representation~\cite{zhou2019continuity}, with each decoder layer applying a bounded rotation update of at most $\pi/4$ per axis.
All metric quantities are normalized by a constant $\rho=1.7$\,m during training and rescaled at inference; we use no learned or per-window scale.

\paragraph{Training data.}
We train on the 3{,}118 scenes of the CA-1M training split~\cite{lazarow2025cubify} at a resolution of $512\times512$.
Training windows are sampled uniformly across scenes, with random gaps of 1 to 5 frames between consecutive views.
We apply standard photometric augmentations per view, \ie, color jitter, blur, noise, and JPEG compression, as well as random zoom crops around the principal point with consistently updated intrinsics.

\paragraph{Semantic targets.}
We encode the CA-1M category names with the SigLIP2 text encoder~\cite{tschannen2025siglip} to build the training vocabulary.
We observe a strong shared directional component among the CA-1M category embeddings in the SigLIP2 embedding space.
To improve semantic discrimination, we subtract the mean $\mu$ of all category embeddings and renormalize them.
The InfoNCE loss contrasts each prediction against all category embeddings with temperature $\tau=0.07$.
Objects labeled with the generic class ``object'' receive no semantic supervision.
In the training split, this applies to 211{,}713 of the 505{,}333 annotated objects (41.9\%), such that 293{,}620 objects (58.1\%) receive semantic supervision.

\paragraph{Losses.}
Hungarian matching and the dimension and rotation losses account for the 24 equivalent axis parameterizations of an oriented cuboid, obtained through orientation-preserving signed axis permutations with corresponding permutations of the cuboid dimensions.
The detection loss weights objectness, center, log-dimension, and rotation terms by 5, 7.5, 2, and 0.5, the cosine and InfoNCE terms by 0.25 and 0.1, and the 2D $\ell_1$ and GIoU terms by 2 and 1.
The detection loss is averaged over all views in the window.

\paragraph{Optimization.}
We train for 100k iterations with AdamW~\cite{loshchilov2017decoupled} on four H100 GPUs, using initial learning rates of $10^{-4}$ for the detector and $10^{-5}$ for the backbone, both reduced to one tenth of their initial values through cosine annealing.
We use gradient accumulation over two steps, resulting in an effective batch size of 48 windows.
For the ablation checkpoints, we use two H100 GPUs for an effective batch size of 24 and a reduced training schedule of 50k iterations, keeping the remaining hyperparameters unchanged.
Training the full model takes approximately two days.

\section{Mapping and Optimization}
\label{sec:supp_mapping}

We use identical mapping parameters across datasets, frame rates, and evaluation settings, without dataset-specific tuning.

\paragraph{Association and merging.}
We use association thresholds of $\tau_c=0.5$\,m and $\tau_s=0.5$.
The semantic landmark embedding $\bar{\mathbf{s}}_j$ is the running mean of all embeddings in its observation history.
After association, a newly initialized landmark is merged with an existing one if their cuboids overlap with an IoU above 0.25 and their embeddings have a cosine similarity of at least 0.8, retaining the older identity and at most one observation per frame.

\paragraph{Association and merging.}
We use $\tau_c=0.5$\,m and $\tau_s=0.5$ and semantic landmark embedding $\bar{\mathbf{s}}_j$ is the running mean of all embeddings in its history.
After association, a newly initialized landmark is merged with an existing one if their cuboids overlap with an IoU above 0.25 and their embeddings have a cosine similarity of at least 0.8, retaining the older identity and at most one observation per frame.

\paragraph{Representative observations.}
To avoid unnecessary computation in the optimization, we group detections from similar viewpoints. 
Consecutive frames whose cameras lie within 0.2\,m and $10^\circ$ of the first camera of the group form a (non-overlapping) viewpoint group.
Only the observation closest to the median cuboid of each group enters the factor graph, while all observations are retained for the embedding and the geometric support.

\paragraph{Factor graph.}
The camera factors of each window connect its newest frame $t$ to the context frames $k$, with diagonal covariance
\begin{equation}
    \Sigma^{\mathrm{cam}}_{tk} =
    (w-1)(t-k)^2
    \operatorname{diag}\big(
        \sigma_R^2\mathbf{I}_3,\,
        \sigma_p^2\mathbf{I}_3
    \big),
\end{equation}
where $\sigma_R=0.005$\,rad and $\sigma_p=0.02$\,m.
To reduce the influence of correlated relative-pose measurements from overlapping windows, we inflate the covariance by a factor of $w-1$.
The quadratic dependence on temporal separation additionally reduces the weight of measurements spanning longer temporal intervals.
Object factors use $\Sigma_{\mathrm{box}}=\sigma_o^2\mathbf{I}_{24}$ with $\sigma_o=0.5$\,m.
The cuboid symmetry is reevaluated at each linearization, and object dimensions are parameterized element-wise as $\mathbf{d}_j=\max(|\boldsymbol{\delta}_j|,\epsilon)$ to ensure positive dimensions without explicit constraints.
All factors use Gaussian noise models without robust kernels, and no priors are imposed on object dimensions.
We use the iSAM2 implementation of GTSAM~\cite{kaess2012isam2,dellaert2012factor} with a relinearization threshold of 0.01 and one update per frame, and report the final estimate without batch refinement.

\section{Evaluation Details}
\label{sec:supp_eval}

\paragraph{Scene mapping evaluation.}
On CA-1M, we use every fifth frame.
On the ScanNet200 validation set, we follow the preprocessing of MapDet3D~\cite{yang2026map}: every 25th frame, ground-truth boxes as axis-aligned bounding boxes of the instance points, and all categories without filtering.
Maps are evaluated after rigid SE(3) alignment to the ground-truth coordinate frame.
The alignment is estimated from corresponding camera centers using Umeyama~\cite{umeyama1991least} with the scale fixed to one, and applied to both camera poses and object cuboids.
We use a standard implementation for class-agnostic AP and AR with oriented 3D IoU on CA-1M and axis-aligned 3D IoU on ScanNet200, where predicted cuboids are converted to their enclosing axis-aligned boxes.
Landmarks are ranked by geometric support and matched greedily: each takes the ground-truth box with the highest IoU and is a true positive if the IoU exceeds the threshold and the box is not yet matched.
For semantic recognition, each landmark is assigned its most similar category name, encoded with SigLIP2 and centered with $\boldsymbol{\mu}$.
Window Sim(3) scales the detection centers and dimensions of each window by the scale of a least-squares Sim(3) fit~\cite{umeyama1991least} of its predicted to its ground-truth camera centers, and reruns association and object optimization with ground-truth cameras.

\paragraph{Trajectory evaluation.}
On the ScanNetV2 test streams, we use every fifth frame and report the ATE after Sim(3) and metric SE(3) alignment.
This temporal stride is a middle ground between SLAM methods, which prefer small camera baselines, and streaming reconstruction methods, which drift over long sequences (Fig.~\ref{fig:supp_stride}).
FPS is measured per frame on a single H100 and includes network inference and mapping, with the factor graph optimized in parallel on a separate CPU thread.

\paragraph{Refinement ablations.}
The refinement ablations in Tab.~\ref{tab:scene_ablations} keep the track assignments of the full method.
Without refinement, cameras chain adjacent relative poses and landmarks keep their fused cuboids, while camera-only and object-only refinement optimize the cameras or the cuboids and keep the other fixed at these estimates.

\section{Additional Results}
\label{sec:supp_results}

\paragraph{Per-frame CA-1M detection.}
Our multi-view detector also performs competitively without map accumulation.
Without externally supplied camera poses, it reaches 19.3 AP$_{25}$ and 42.0 AR$_{25}$, compared with 16.9 and 40.3 for pose-assisted MapDet3D (Tab.~\ref{tab:ca1m_detection}).

\begin{table}[t]
    \centering
    \footnotesize
    \setlength{\tabcolsep}{4pt}
    \begin{tabular}{lccccc}
        \toprule
        Method & Views & GT poses
        & AP$_{25}$ & AR$_{25}$ & AP$_{50}$ \\
        \midrule
        Cube R-CNN~\cite{brazil2023omni3d}
        & Single & -- & \hphantom{0}4.6 & 20.1 & 1.0 \\
        CuTR~\cite{lazarow2025cubify}
        & Single & -- & 13.5 & 35.4 & 2.4 \\
        MapDet3D~\cite{yang2026map}
        & Multi & \cmark & 16.9 & 40.3 & 3.5 \\
        \textbf{Ours}
        & Multi & \xmark & \textbf{19.3} & \textbf{42.0} & \textbf{5.2} \\
        \bottomrule
    \end{tabular}
    \caption{\textbf{Per-frame class-agnostic 3D detection on CA-1M} (\%).
        Unlike Tab.~1, this does not evaluate the accumulated map but single-frame predictions without filtering or scene-level refinement.}
    \label{tab:ca1m_detection}
\end{table}

\paragraph{Error analysis.}
To identify the dominant sources of mapping error, we replace individual predicted quantities of matched detections with their ground-truth counterparts and rerun scene inference (Tab.~\ref{tab:supp_oracle}).
Object-center estimation emerges as the dominant bottleneck, reflecting the difficulty of estimating metric depth from RGB images.
Ground-truth centers increase AP$_{25}$ from 14.2 to 25.4 on CA-1M and from 20.2 to 37.2 on ScanNet200, while increasing AP$_{50}$ by approximately four- to eightfold.
The resulting AP$_{25}$ is comparable to that obtained with window Sim(3) correction (26.1 and 35.1), which jointly corrects camera poses and detection scale.
Ground-truth cameras alone provide smaller gains (+4.8 and +1.2 AP$_{25}$), as the detections within a window are coupled with its estimated camera poses.
Replacing camera poses while retaining uncorrected detections may therefore underestimate the contribution of camera pose errors to mapping performance.

\begin{table}[t]
    \centering
    \footnotesize
    \setlength{\tabcolsep}{2.5pt}
    \begin{tabular}{lcccccccc}
        \toprule
        & \multicolumn{4}{c}{CA-1M}
        & \multicolumn{4}{c}{ScanNet} \\
        \cmidrule(lr){2-5}
        \cmidrule(lr){6-9}
        Oracle
        & AP$_{25}$ & AP$_{50}$ & AR$_{25}$ & ATE
        & AP$_{25}$ & AP$_{50}$ & AR$_{25}$ & ATE \\
        \midrule
        SLALOM
        & 14.2 & \hphantom{0}3.5 & 24.0 & 8.7
        & 20.2 & \hphantom{0}2.6 & 39.0 & 16.9 \\
        GT camera
        & 19.0 & \hphantom{0}5.6 & 29.8 & 0.0
        & 21.4 & \hphantom{0}2.9 & 41.2 & \hphantom{0}0.0 \\
        GT center
        & \textbf{25.4} & \textbf{13.9} & \textbf{37.0} & 8.3
        & \textbf{37.2} & \textbf{20.4} & \textbf{63.0} & 16.9 \\
        GT size
        & 15.6 & \hphantom{0}5.1 & 26.3 & 8.7
        & 23.6 & \hphantom{0}4.0 & 45.4 & 16.9 \\
        GT rotation
        & 14.7 & \hphantom{0}3.7 & 24.5 & 8.7
        & 18.3 & \hphantom{0}2.8 & 35.6 & 16.9 \\
        \bottomrule
    \end{tabular}
    \caption{\textbf{Oracle error analysis.}
        Each row replaces one predicted quantity of the matched detections with its ground truth.
        AP and AR in \%, ATE in cm after metric SE(3) alignment.}
    \label{tab:supp_oracle}
\end{table}

\paragraph{Window length.}
We train a variant with 2 to 8 random views per window and evaluate it with 2 to 12 views on CA-1M (Tab.~\ref{tab:supp_window}).
At four views, it matches the main model (14.6 \vs 14.2 AP$_{25}$), and with two views, it still reaches 13.2 AP$_{25}$ and 10.4\,cm ATE.
Accuracy improves up to 10 views (16.6 AP$_{25}$, 27.3 AR$_{25}$, 6.4\,cm ATE), beyond the training range, and saturates thereafter.
However, every frame requires a forward pass over its full window, such that the latency grows roughly linearly from 45\,ms with 2 views and 63\,ms with 4 views to 146\,ms with 10 views (22.2, 16.0, and 6.8\,FPS).
Going from 4 to 10 views thus gains 2.0 AP$_{25}$ but reduces the throughput to less than half.
Since online mapping in practical applications, \eg, robotics or AR, has to keep pace with the incoming video, inference speed matters as much as accuracy.
Training on longer windows also requires a smaller batch size and about twice the time to see the same number of windows.
We therefore use four views in the main model as a practical trade-off between accuracy, inference throughput, and training cost.

\paragraph{Strided inference.}
Since all $w$ views of a window are decoded, consecutive windows can advance by a stride of $r<w$ frames, with each window contributing detections from its $r$ newest views.
The remaining overlap connects successive windows through shared camera poses.
This reduces the number of forward passes and provides a trade-off between speed and accuracy at inference time without retraining.
On CA-1M, increasing the stride from 1 to 2 and 3 reduces AP$_{25}$ by only 0.6 and 1.1 points, respectively, while substantially increasing throughput (Tab.~\ref{tab:supp_strided}).
With window Sim(3) correction, AP$_{25}$ remains nearly unchanged (26.1, 26.0, and 25.7), suggesting that the degradation primarily stems from camera pose and scale estimation rather than context-view detections.

\begin{table}[t]
    \centering
    \footnotesize
    \setlength{\tabcolsep}{4.5pt}
    \begin{tabular}{ccccccc}
        \toprule
        Views
        & AP$_{15}$ & AP$_{25}$ & AP$_{50}$
        & AR$_{25}$ & ATE [cm] & FPS \\
        \midrule
        2  & 19.1 & 13.2 & 3.0 & 21.9 & 10.4 & \textbf{22.2} \\
        3  & 20.1 & 13.9 & 3.3 & 22.8 & 9.0 & 18.7 \\
        4  & 21.3 & 14.6 & 3.6 & 24.0 & 8.3 & 16.0 \\
        6  & 22.2 & 15.4 & 3.7 & 25.4 & 7.5 & 11.3 \\
        8  & 23.2 & 16.0 & 4.0 & 26.4 & 6.6 & 8.5 \\
        10 & \textbf{23.8} & \textbf{16.6} & \textbf{4.1} & \textbf{27.3} & \textbf{6.4} & 6.8 \\
        12 & 23.7 & 16.4 & 4.0 & 26.9 & \textbf{6.4} & 5.7 \\
        \bottomrule
    \end{tabular}
    \caption{\textbf{Window length on CA-1M.}
        Variant trained with 2 to 8 views per window.
        AP and AR in \%, ATE after metric SE(3) alignment, FPS of the network on a single H100.}
    \label{tab:supp_window}
\end{table}

\begin{table}[t]
    \centering
    \footnotesize
    \setlength{\tabcolsep}{4pt}
    \begin{tabular}{ccccccc}
        \toprule
        & \multicolumn{4}{c}{SE(3)} & Win.\ Sim(3) & \\
        \cmidrule(lr){2-5}\cmidrule(lr){6-6}
        Stride $r$
        & AP$_{15}$ & AP$_{25}$ & AP$_{50}$ & AR$_{25}$
        & AP$_{25}$ & FPS \\
        \midrule
        1 & \textbf{20.7} & \textbf{14.2} & \textbf{3.5} & \textbf{24.0} & \textbf{26.1} & 15.8 \\
        2 & 19.9 & 13.6 & 3.3 & 23.4 & 26.0 & 31.7 \\
        3 & 19.4 & 13.1 & 3.3 & 22.8 & 25.7 & \textbf{43.4} \\
        \bottomrule
    \end{tabular}
    \caption{\textbf{Strided inference on CA-1M.}
        Main model ($w=4$) with window stride $r$, \ie, each forward pass contributes the detections of its $r$ newest views.
        AP and AR in \%.
        FPS is the network throughput on a single H100 from the per-window latency of 63\,ms, as the factor graph runs in parallel on a separate CPU thread.}
    \label{tab:supp_strided}
\end{table}

\begin{figure}[t]
    \centering
    \includegraphics[width=\linewidth]{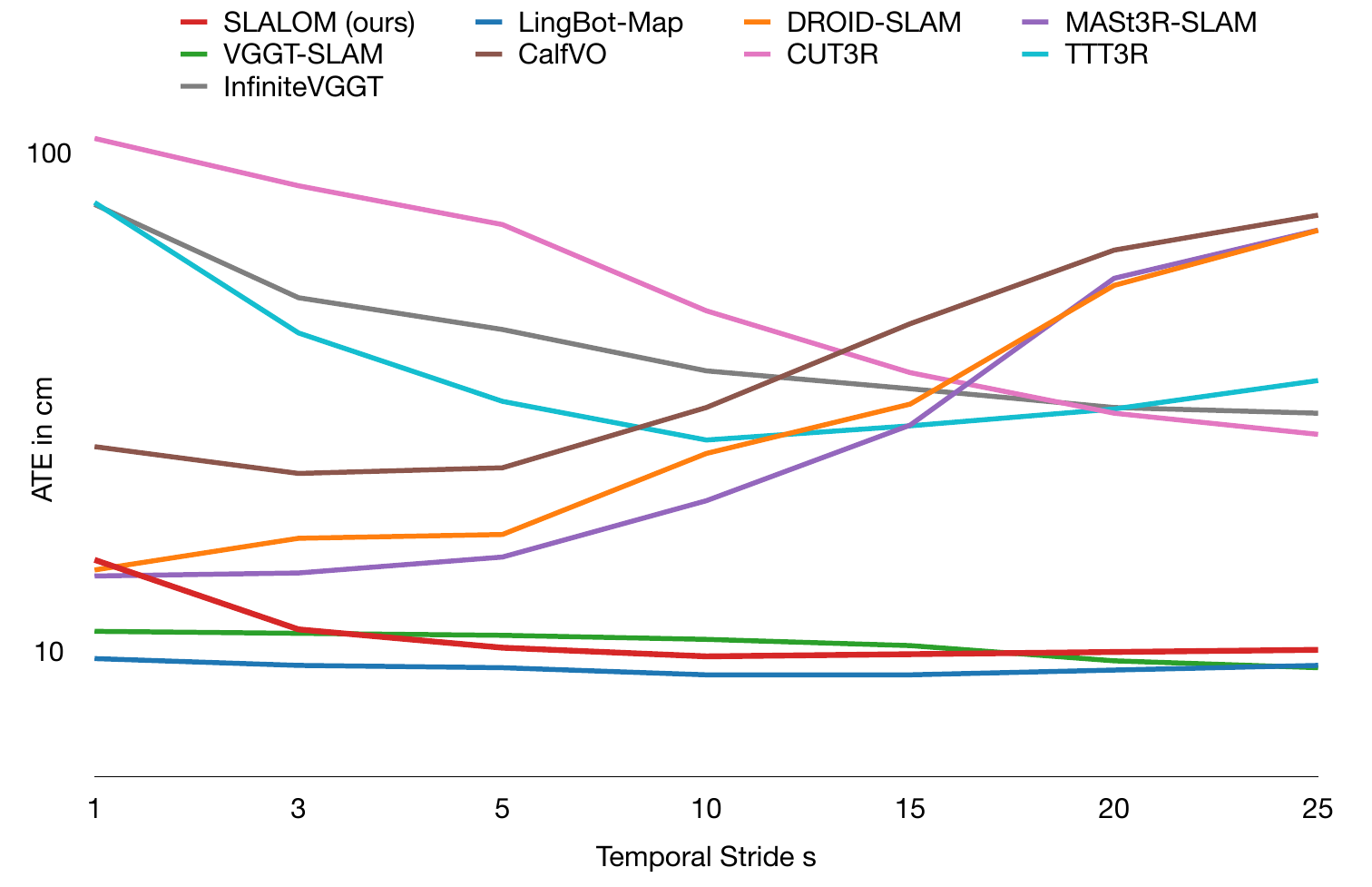}
    \caption{\textbf{Trajectory accuracy under temporal subsampling.}
        Sim(3)-aligned ATE on the 100 ScanNetV2 test scenes for every $s$-th frame of the 30\,Hz streams (log scale, strides spaced evenly).}
    \label{fig:supp_stride}
\end{figure}

\paragraph{Robustness to the input frame rate.}
We subsample the 30\,Hz ScanNetV2 test streams with a temporal stride $s\in\{1,3,5,10,15,20,25\}$ and report the Sim(3)-aligned ATE on the 100 test scenes (Fig.~\ref{fig:supp_stride}).
Stride 5 is the setting of Tab.~2, and all parameters are fixed across strides.
The methods fall into three groups.
Tracking-based visual odometry and SLAM methods rely on small inter-frame motion and degrade with increasing stride.
Streaming methods with a recurrent state instead accumulate drift over long sequences and benefit from subsampling.
LingBot-Map, VGGT-SLAM, and SLALOM remain stable across strides, while SLALOM additionally constructs a persistent metric-scale object map.

SLALOM exhibits higher trajectory error at the full input frame rate ($s=1$), which we attribute to a mismatch between the inter-frame camera motion encountered during training and evaluation (Tab.~\ref{tab:supp_motion}).
CA-1M is recorded at 10\,Hz, such that consecutive training frames are farther apart than consecutive ScanNet frames, and its cameras additionally rotate faster.
With training gaps of 1 to 5 frames, the training motion corresponds to ScanNet strides of roughly 3 to 25, which coincides with the range in which SLALOM is stable, while $s=1$ lies below it.
Accordingly, $s=3$, which matches the frame interval of CA-1M, already recovers most of the gap.
Higher-frame-rate training data or motion-based frame selection at inference could mitigate this performance gap.

\begin{table}[t]
    \centering
    \footnotesize
    \setlength{\tabcolsep}{5pt}
    \begin{tabular}{rcccc}
        \toprule
        & \multicolumn{2}{c}{CA-1M (10\,Hz)}
        & \multicolumn{2}{c}{ScanNetV2 (30\,Hz)} \\
        \cmidrule(lr){2-3}
        \cmidrule(lr){4-5}
        Stride $s$
        & Rot.\ [$^\circ$] & Trans.\ [cm]
        & Rot.\ [$^\circ$] & Trans.\ [cm] \\
        \midrule
        1  & \hphantom{0}2.6 & \hphantom{0}2.8 & \hphantom{0}0.6 & \hphantom{0}1.0 \\
        5  & 12.6 & 13.9 & \hphantom{0}2.8 & \hphantom{0}4.4 \\
        10 & 23.7 & 26.5 & \hphantom{0}5.3 & \hphantom{0}8.7 \\
        15 & 33.0 & 36.7 & \hphantom{0}7.7 & 12.7 \\
        20 & 40.3 & 44.9 & 10.0 & 16.6 \\
        25 & 45.8 & 51.4 & 12.2 & 20.4 \\
        \bottomrule
    \end{tabular}
    \caption{\textbf{Inter-frame camera motion.}
        Median relative rotation and translation between frames $i$ and $i+s$, pooled over all frame pairs of the training (CA-1M) and test (ScanNetV2) scenes.
        Training windows use frame gaps of $s\in\{1,\dots,5\}$.}
    \label{tab:supp_motion}
\end{table}

\begin{figure*}[t]
    \centering
    \includegraphics[width=\linewidth]{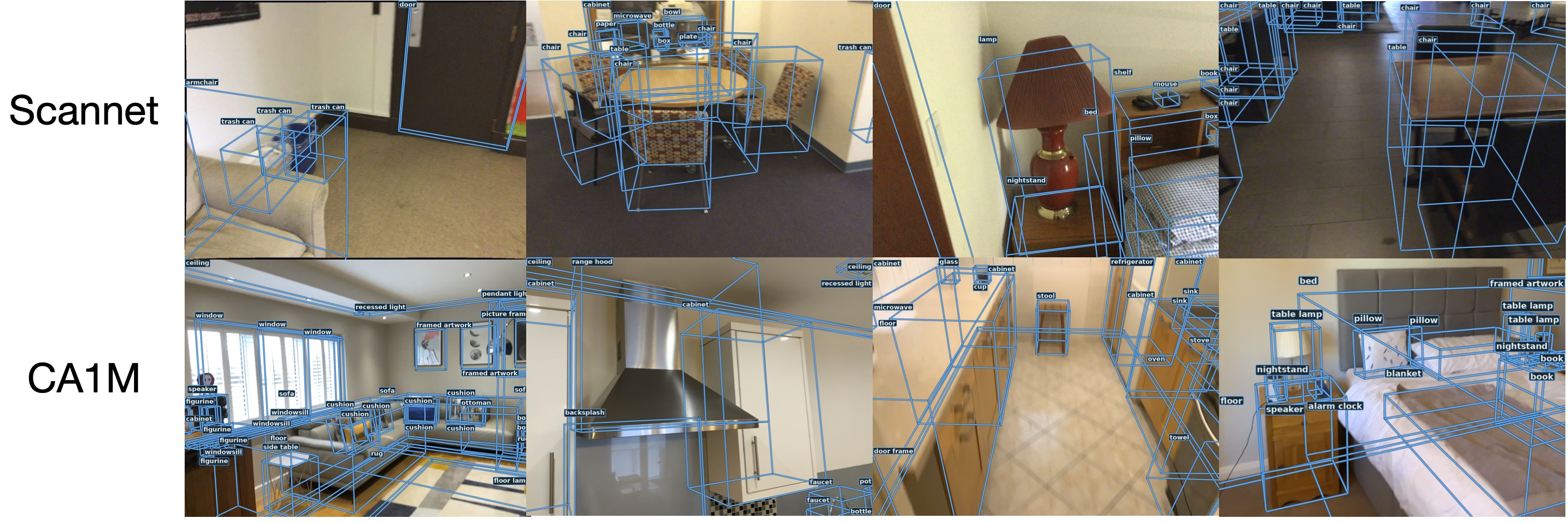}
    \caption{\textbf{Qualitative results.}
        Object maps of SLALOM projected into individual frames of ScanNet (top) and CA-1M (bottom), with assigned semantic labels.}
    \label{fig:supp_qualitatives}
\end{figure*}

\paragraph{Qualitative results.}
Fig.~\ref{fig:supp_qualitatives} shows object maps of SLALOM projected into individual frames of ScanNet and CA-1M, complementing the CA-1M maps in Fig.~\ref{fig:qualitatives}.
The maps cover both large structures, \eg, cabinets, beds, and sofas, and small objects, \eg, cups, a computer mouse, or an alarm clock, with consistent cuboids and plausible labels in living rooms, kitchens, bedrooms, and offices.
On ScanNet, the model transfers to blurrier frames from a different capture setup without fine-tuning.

\begin{figure*}[t]
    \centering
    \includegraphics[width=\linewidth]{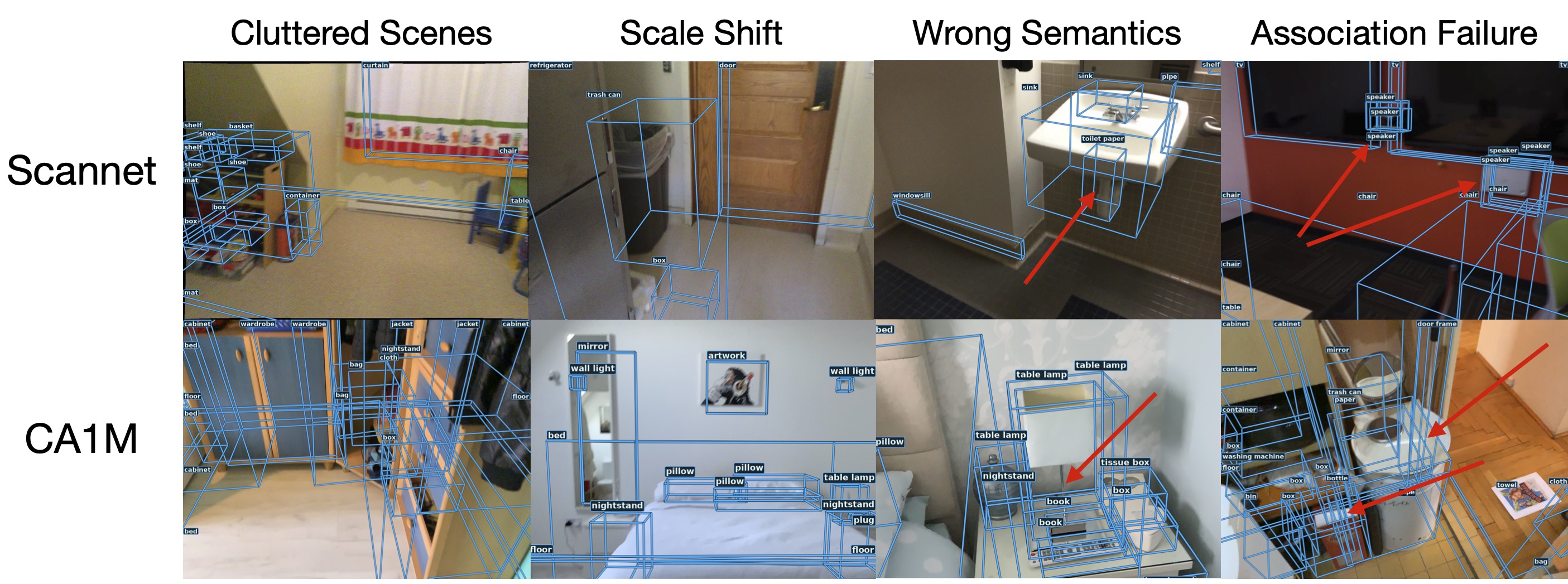}
    \caption{\textbf{Failure cases.}
        Object maps of SLALOM projected into individual frames of ScanNet (top) and CA-1M (bottom), with assigned semantic labels.
        Red arrows mark the failures discussed in the text.}
    \label{fig:supp_failures}
\end{figure*}

\paragraph{Failure cases.}
Fig.~\ref{fig:supp_failures} shows typical failure modes on ScanNet and CA-1M.
In cluttered scenes, many small and partially occluded objects lie close together, and the map contains missed, merged, and duplicated objects.
Errors in the estimated metric scale displace and resize the cuboids relative to the observed objects.
This is more pronounced on ScanNet, whose frames are blurrier and differ from the CA-1M training data, in line with the larger gain from ground-truth centers in the error analysis (Tab.~\ref{tab:supp_oracle}).
Semantic labels can be wrong for parts of larger objects and for small, ambiguous items, \eg, the pedestal of a sink labeled as toilet paper.
Incorrect semantic labels are not directly penalized by the class-agnostic metrics, but erroneous embeddings can affect geometric mapping through semantic gating during association.
Finally, association fails for adjacent objects of the same category, such as the stacked speakers on ScanNet.
Their detections lie within the center-distance threshold of several landmarks and can be assigned to the wrong one, and unmatched detections initialize new landmarks that overlap too little with the existing ones to be merged, which leaves duplicated cuboids.

\end{document}